\documentclass{scrartcl}

\usepackage{amsmath}
\usepackage{booktabs}
\usepackage{makecell}
\usepackage[standard,thmmarks,amsmath]{ntheorem}
\theoremstyle{plain}
\newtheorem{assumption}{Assumption}
\usepackage{graphicx}
\usepackage[maxnames=99]{biblatex}
\usepackage{hyperref}
\hypersetup{
  pdfauthor={Christian Offen},
  pdftitle={Gaussian processes with general linear observations at noisy inputs: analysis, computation, and physics-informed applications},
  pdfsubject={Physics-informed noisy input Gaussian processes}
}
\usepackage[capitalise,noabbrev]{cleveref}
\crefname{assumption}{Assumption}{Assumptions}
\makeatletter
\AddToHook{cmd/appendix/before}{\def\cref@section@alias{appendix}\def\cref@subsection@alias{appendix}}
\makeatother

\usepackage{scalerel}
\usepackage{tikz}
\usetikzlibrary{svg.path}
\definecolor{orcidlogocol}{HTML}{A6CE39}
\tikzset{
  orcidlogo/.pic={
    \fill[orcidlogocol] svg{M256,128c0,70.7-57.3,128-128,128C57.3,256,0,198.7,0,128C0,57.3,57.3,0,128,0C198.7,0,256,57.3,256,128z};
    \fill[white] svg{M86.3,186.2H70.9V79.1h15.4v48.4V186.2z}
                 svg{M108.9,79.1h41.6c39.6,0,57,28.3,57,53.6c0,27.5-21.5,53.6-56.8,53.6h-41.8V79.1z M124.3,172.4h24.5c34.9,0,42.9-26.5,42.9-39.7c0-21.5-13.7-39.7-43.7-39.7h-23.7V172.4z}
                 svg{M88.7,56.8c0,5.5-4.5,10.1-10.1,10.1c-5.6,0-10.1-4.6-10.1-10.1c0-5.6,4.5-10.1,10.1-10.1C84.2,46.7,88.7,51.3,88.7,56.8z};
  }
}

\newcommand\orcidicon[1]{\href{https://orcid.org/#1}{\mbox{\scalerel*{
\begin{tikzpicture}[yscale=-1,transform shape]
\pic{orcidlogo};
\end{tikzpicture}
}{|}}}}

\renewcommand{\boldsymbol}[1]{#1} % deactivate my attempt to consistently differentiate R^nd variables from others.

\DeclareMathOperator*{\supp}{\mathrm{supp}}
\DeclareMathOperator*{\KL}{\mathrm{KL}}

\title{Gaussian processes with general linear observations at noisy inputs}
\subtitle{Analysis and physics-informed applications}

\begin{document}

\author{Christian Offen ${\protect \orcidicon{0000-0002-5940-8057}}$\\
	University of Birmingham, School of Mathematics\\
	Watson Building Edgbaston, Birmingham B15 2TT,	UK\\
	c.offen@bham.ac.uk}

\maketitle

\begin{abstract}
When a Gaussian process (GP) prior $\tilde Z$ is conditioned on point observations at noisy input locations, the posterior $\mathring{Z}$ is non-Gaussian and computationally intractable. Noisy input GPs (NIGPs) have been proposed as a computable approximation to $\mathring Z$ by McHutchon and Rasmussen. This article extends NIGPs to arbitrary linear observables at noisy locations, including observations of derivatives, averages, or linear differential operators. We introduce a rigorous framework for the extended NIGP: we prove existence generally and establish uniqueness and geometric convergence under an explicit contraction condition that is fulfilled when the input noise is not too large. Extended NIGPs naturally model observations at noisy locations. We demonstrate applications of extended NIGPs in physics-informed machine learning (PIML) and probabilistic numerical solvers.
\end{abstract}

% abbreviation
\def\d{\mathrm{d}}
\def\eps{\epsilon}
\def\p{\partial}
\def\R{\mathbb{R}}
\def\N{\mathbb{N}}
\def\Z{\mathbb{Z}}

\section{Introduction}

When a Gaussian process prior $\tilde{Z}$ is conditioned on $n$ observations $\tilde Z(y_i^\ast - \eps_i) = z_i^\ast$, $i=1,\ldots,n$, at noisy inputs $y_i^\ast \in \R^d$ with noise $\boldsymbol{\eps} = (\eps_1, \ldots, \eps_n)^\top \in \R^{nd}$ modelled as a centred, normal random vector, then the resulting posterior process $\mathring{Z} = \tilde{Z}|\{\tilde Z(y_i^\ast - \eps_i) = z_i^\ast\}_{i=1}^n$ is {\em not} Gaussian and computation of its moments requires computationally expensive sampling or numerical integration. 
As an approximation to $\mathring Z$, McHutchon and Rasmussen propose to consider the inputs as deterministic and translate their noise to the output \cite{McHutchonThesis,McHutchonNIPS2011}. This yields a sequence of computable {\em heteroscedastic} GPs, i.e.~a GP with varying output noise, that approximate a limit, called NIGP (noisy input GP). 
%Other approaches for handling uncertain inputs in GPs include point-estimate optimisation of latent inputs \cite{Lawrence2005} and variational marginalisation over input uncertainty (Bayesian Gaussian Process Latent Variable Model) \cite{TitsiasLawrence2010,DeepGPs2013}.
Other approaches for treating uncertain inputs in GPs include optimising the latent input via maximum likelihood \cite{Lawrence2005} and variationally integrating out uncertainty (Bayesian Gaussian Process Latent Variable Model) \cite{TitsiasLawrence2010,DeepGPs2013}.

Various extensions and related approaches to NIGPs exist, including methods addressing computational aspects \cite{Bijl2017} or considering the ordering of measurement data \cite{Tran2015}. This should be contrasted with work addressing the prediction rather than the learning of GPs at noisy input locations \cite{Girard2005}.
While the approaches mentioned above relate to point observations, GPs can be constrained to fulfil general linear conditions. Such conditions include derivative observations, observation of averages, or differential equations constraints \cite{Jidling2017}.
When the condition is a differential equation, the technique is known as {\em physics-informed GP regression} \cite{pfoertner2024physicsinformedgaussianprocessregression}, which is part of the probabilistic numerics framework \cite{HennigOsborneKersting2022} and relates to GP solvers for PDEs \cite{CHENOwhadi2021,WeilandPfoertnerHenning2025}.
Also see the survey article \cite{Swiler2021}.
Recent examples of GPs with differential equations constraints include the use of the Euler--Lagrange equation \cite{Off2025} or Hamilton equations \cite{hu2025Ham,Bertalan2019}, which enable physics-informed machine learning (PIML) of dynamical systems with GPs. However, these works assume noise-free input locations of observations.

This article extends NIGP from point observations to general linear constraints with noisy inputs. It extends the literature in the following ways.

\begin{itemize}
	
	\item Extension. We extend NIGP to a setting, where general linear functionals of the process are observed at noisy input locations, rather than point evaluations.
	Examples of such linear observations include, for instance, average values, derivatives, and differential equations constraints.
	The method by McHutchon and Rasmussen (NIGP for point observations) can be recovered as a special case by using evaluation functionals as observables.
	
	\item Theory. We rigorously prove general existence of the posterior GP that our NIGP extension constitutes. Moreover, under a contraction assumption that is always fulfilled when the input noise is sufficiently small, we prove uniqueness and geometric convergence of a practically computable approximating sequence of GPs to the NIGP in finite-dimensional distributions and provide further analysis.
	
	\item Application. We show fundamental examples and applications to physics-informed machine learning (PIML) introducing {\em physics-informed NIGP} for learning Hamiltonian and Lagrangian dynamics. Moreover, we show an application to probabilistic numerical solvers that solve a PDE with interior point measurements at noisy locations (measurement locations). 
	
	%\item Computation. We introduce a new way of computing NIGPs that reduces an iteration of GPs to a fixed-point iteration in $\R^{nd}$.

\end{itemize}

% Moreover, we complement the discussion of McHutchon and Rasmussen with an analysis of the limit of the sequence of the GPs and discuss convergence properties of the sequence of GPs.

The article is organised as follows. \Cref{sec:Setting} introduces the problem statement and setting of the article, with further details provided in \cref{app:WienerSpaceSetting}. \Cref{sec:MathringZExistence} proves the existence of the non-Gaussian model $\mathring{Z}$, which our extended NIGP $S$ approximates and against which $S$ will be compared in the numerical experiments. \Cref{sec:MainThmStatements} states the main theorems of this article: the existence and uniqueness statements for $S$ and the convergence statements for our algorithm. These are proved in \cref{sec:proofsMain}. \Cref{sec:Applications} shows applications of our method to basic examples, physics-informed machine learning, and probabilistic numerics.
Additional material is supplied in appendices.

Readers mostly interested in algorithmic aspects may view the setting in \cref{sec:Setting}, the statement of the central theorems in \cref{sec:MainThmStatements}, and the numerical experiments in \cref{sec:Applications}.
Source code is provided via the GitHub repository \href{https://github.com/Christian-Offen/noisy-physicsGP}{https://github.com/Christian-Offen/noisy-physicsGP}.

\section{Setting}\label{sec:Setting}

For a mean function $m$ and a symmetric positive definite kernel $k$ on $\R^d$
whose RKHS $U$ is separable (e.g.\ $k$ continuous), assume $m\in U$ and consider a GP prior $\tilde Z \sim \mathcal{N}(m,k)$. 
Consider a continuously Fr\'echet differentiable family of observables $f \colon \R^d \to U^\ast$, where $U^\ast$ is the functional analytic dual to $U$. 
Consider noisy positions $\boldsymbol{y}^\ast= (y_1^\ast, \ldots, y_n^\ast) \in (\R^{d})^n$ for the observations.
Let $\boldsymbol{\eps} = (\eps_1,\ldots,\eps_n) \sim \mathcal{N}(\boldsymbol{0},\Sigma_{\boldsymbol{\eps}})$ model the error vector for $y_1^\ast, \ldots, y_n^\ast$.
Moreover, consider noisy observation values $z_1^\ast, \ldots, z_n^\ast \in \R$ and let $\boldsymbol{\eta} = (\eta_1,\ldots,\eta_n) \sim \mathcal{N}(\boldsymbol{0},\Sigma_{\boldsymbol{\eta}})$ model the error vector for $\boldsymbol{z}^\ast = (z_1^\ast, \ldots, z_n^\ast)$.
We consider the observations 
\begin{equation}
	\label{eq:Observations}
	f(y_i^\ast - \eps_i)(\tilde Z) = z_i^\ast - \eta_i \qquad (i=1,\ldots,n).
\end{equation}
\Cref{app:WienerSpaceSetting} contains a precise definition of the application of a random functional to $\tilde Z$ by realising $\tilde Z$ on an abstract Wiener space
$(\mathcal B,U,\mu)$.% as in \eqref{eq:AWSGP}.
Throughout the article, we impose the following assumptions on the observations.
%\begin{assumption}\label{ass:assumption}
%\;
%\begin{enumerate}
%\item %The noisy position vector $y^\ast$ lies in the support $\supp(P_X)$ of the measure $P_X$ of $X$ and 
%The noisy observation vector $z^\ast$ lies in the support $\supp(P_W)$.
%\item 
%%For $P_X$-almost all $\boldsymbol{x}=(x_1,\ldots,x_n) \in (\R^d)^n$ and for $\boldsymbol{x} = \boldsymbol{y^\ast}$, the matrix
%For all $\boldsymbol{x}=(x_1,\ldots,x_n) \in \supp(P_X) \subset (\R^d)^n$, the matrix
%\[
%\Sigma_{WW}(\boldsymbol x) = \left(\left\langle f(x_i),f(x_k) \right\rangle_{U^\ast}\right)_{i,k} + \Sigma_{\boldsymbol{\eta}} \in \R^{n \times n}
%\]
%is symmetric positive definite and the smallest eigenvalue of $\Sigma_{WW}(\boldsymbol x)$ bounded below by $\delta$ for some $\boldsymbol{x}$-independent $\delta>0$. This is fulfilled automatically when $\Sigma_{\boldsymbol{\eta}}$ is symmetric positive definite.
%
%
%\item The following second moments are finite $\mathbb E\bigl[\|f(y_i^\ast-\eps_i)\|_{U^\ast}^2\bigr]<\infty$ for $i=1,\ldots,n$.
%%, so that $f(y_i^\ast-\eps_i)(\tilde Z)\in L^2(\Omega\times\mathcal B,\mathbb P\otimes\mu)$ is defined by \eqref{eq:FXZ}.
%
%\end{enumerate}
%
%\end{assumption}

\begin{assumption}[plausibility, definiteness]\label{ass:assumptionGlobal}
	\;
	\begin{enumerate}
		
		 \item The following second moments are finite $\mathbb E\bigl[\|f(y_i^\ast-\eps_i)\|_{U^\ast}^2\bigr]<\infty$ for $i=1,\ldots,n$.
		
		\item Let $W_i = f(y_i^\ast - \eps_i)(\tilde Z) + \eta_i$, $W= (W_1,\ldots,W_n)$ with measure $P_W$. The noisy observation vector $z^\ast$ lies in the support $\supp(P_W)$.
		\item The matrix
		\[
		\Sigma_{AA} = \left(\left\langle f(y_i),f(y_k) \right\rangle_{U^\ast}\right)_{i,k} + \Sigma_{\boldsymbol{\eta}} \in \R^{n \times n}
		\]
		is symmetric positive definite with smallest eigenvalue $\delta>0$.	
	\end{enumerate}
\end{assumption}

(Part 1 of \cref{ass:assumptionGlobal} allows us to define $W$ as shown in \cref{sec:RandomFunctoGPApp}.)

The prior GP $\tilde Z$, the random vector $\boldsymbol{\eps}$, and the random vector $\boldsymbol{\eta}$ are stochastically independent.
The conditional stochastic process (see \cref{prop:mathringZMoments} for existence)
%(assuming the marginal likelihood of the observation \eqref{eq:Observations} exists)
\begin{equation}\label{eq:defZRing}
\mathring{Z}(y) = \tilde Z(y) \mid \{ f(y_i^\ast - \eps_i)(\tilde Z) =  z_i^\ast - \eta_i \}_{i=1}^n
\end{equation}
is {\em non}-Gaussian and not conveniently computationally tractable. Therefore, the conditions are approximated by expanding $f$ around $y_i^\ast$ and truncated at linear order in $\eps_i$. This yields the process
\begin{equation}\label{eq:defZ}
Z(y) = \tilde Z(y) \mid \{ f(y_i^\ast)(\tilde Z) - \eps_i^\top \nabla f(y_i^\ast)(\tilde Z) - z_i^\ast + \eta_i= 0 \}_{i=1}^n.
\end{equation}
Here $\eps_i^\top \nabla f(y_i^\ast) = D f(y_i^\ast)[\eps_i]$ denotes the Fr\'echet derivative of $f$ at $y_i^\ast$ along the random direction $\eps_i$. In other words, for the unit vectors $t_1,\ldots,t_d \in \R^d$ 
\[
\nabla f(y_i^\ast) = \begin{pmatrix}
	D f(y_i^\ast)[t_1], & \ldots, & D f(y_i^\ast)[t_d]
\end{pmatrix}^\top \in (U^\ast)^d.
\]
We refer to \cref{sec:derivs-random-directions}, more precisely \cref{def:Dfyeps} and \eqref{eq:random-directional-derivative-applied-to-GP}, for a precise development of the notion of a derivative of $f$ along a random direction.

The non-linear coupling of the random variables $\eps_i$ and $\tilde Z$ causes the posterior $Z$ to be non-Gaussian, which prevents efficient computations.
%(If $d=1$, $f'(y_i^\ast)[\eps_i](\tilde{Z})$ can be understood as the product of the random variables $f'(y_i^\ast)(\tilde{Z})$ and $\eps_i$.)
To obtain a GP instead, the idea is to replace $\tilde Z$ in $\nabla f(y_i^\ast)(\tilde Z)$ by the posterior mean of the GP, effectively ignoring the variance of the derivative observations and their covariances with the process: in other words, we consider a GP $S$ that fulfils 
\begin{equation}\label{eq:SDef}
S(y) = \tilde Z(y) \mid \{ f(y_i^\ast)(\tilde Z) - \eps_i^\top \nabla f(y_i^\ast)(\mathbb E[S]) - z_i^\ast + \eta_i = 0 \}_{i=1}^n.
\end{equation}
The formula \eqref{eq:SDef} is not explicitly computable since the conditions reference the posterior process. We will prove existence of $S$ and a uniqueness result for $S$ and show how to compute $S$ in \cref{sec:MainThmStatements} with proofs contained in \cref{sec:proofsMain}.
\Cref{sec:CompareSZ} compares the GPs $Z$ and $S$.

%We will discuss the existence of $S$ and compare $Z$ and $S$ later in the context of computing approximations to $S$.

\section{Existence of $\mathring Z$ and its first two moments}\label{sec:MathringZExistence}

This section discusses the stochastic process $\mathring Z$, which has motivated the definition of the extended NIGP $S$. Readers mostly interested in algorithmic aspects might want to skip to \cref{sec:MainThmStatements}.

We remain in the setting of \cref{sec:Setting}, including \cref{ass:assumptionGlobal}. In this section, we consider the following additional assumption. Let $P_X$ be the measure of $X= (X_1,\ldots,X_n)$ with $X_i = y_i^\ast - \eps_i$.

\begin{assumption}\label{ass:ExistenceAssumptions}
%	\;
	%\begin{enumerate}
	%	\item 
		%For $P_X$-almost all $\boldsymbol{x}=(x_1,\ldots,x_n) \in (\R^d)^n$ and for $\boldsymbol{x} = \boldsymbol{y^\ast}$, the matrix
		
		For all $\boldsymbol{x}=(x_1,\ldots,x_n) \in \supp(P_X) \subset (\R^d)^n$, the matrix
		\[
		\Sigma_{WW}(\boldsymbol x) = \left(\left\langle f(x_i),f(x_k) \right\rangle_{U^\ast}\right)_{i,k} + \Sigma_{\boldsymbol{\eta}} \in \R^{n \times n}
		\]
		is symmetric positive definite and the smallest eigenvalue of $\Sigma_{WW}(\boldsymbol x)$ bounded below by $\delta$ for some $\boldsymbol{x}$-independent $\delta>0$. This is fulfilled automatically when $\Sigma_{\boldsymbol{\eta}}$ is symmetric positive definite.

		%\item The following second moments are finite $\mathbb E\bigl[\|f(y_i^\ast-\eps_i)\|_{U^\ast}^2\bigr]<\infty$ for $i=1,\ldots,n$.
		%, so that $f(y_i^\ast-\eps_i)(\tilde Z)\in L^2(\Omega\times\mathcal B,\mathbb P\otimes\mu)$ is defined by \eqref{eq:FXZ}.
		
%	\end{enumerate}
\end{assumption}			

%Part 2 of \cref{ass:ExistenceAssumptions} allows us to define $W_i = f(X_i)(\tilde Z) + \eta_i$, $W= (W_1,\ldots,W_n)$ with measure $P_W$ (see \cref{sec:RandomFunctoGPApp}).

%Denote $X_i = y_i^\ast - \eps_i$, $X= (X_1,\ldots,X_n)$ with measure $P_X$, $W_i = f(X_i)(\tilde Z) + \eta_i$, $W= (W_1,\ldots,W_n)$ with measure $P_W$.

\begin{theorem}\label{prop:mathringZMoments}
We can define the conditional process
\begin{equation}\label{eq:defZRingThm}
	\mathring{Z}(y) = \tilde Z(y) \mid \{ f(X_i)(\tilde Z) =  z_i^\ast - \eta_i \}_{i=1}^n.
\end{equation}
The first two moments of $\mathring{Z}$ exist pointwise.
\end{theorem}

\begin{proof}
	%Let $\boldsymbol{X} = (X_1,\ldots,X_n)^\top$ with $X_i = y_i^\ast - \eps_i$ %, i.e.\ $\boldsymbol{X}$ follows the law of $\mathcal{N}(\boldsymbol{y}^\ast, \Sigma_{\boldsymbol{\eps}})$ with probability density denoted by $p_X$.
	%and measure $P_X$. %\footnote{We allow some or all variables $X_i$ to be deterministic. $p_X\d\boldsymbol{x}$ is notation for the measure without implying existence of a density.}
	%Let $\boldsymbol{W} = (W_1,\ldots,W_n)^\top$ be the $\mathbb{R}^n$-valued random variable defined by $W_i = f(X_i)(\tilde Z) + \eta_i$ (see \cref{sec:RandomFunctoGPApp} for existence). 
	For $\boldsymbol{x} = (x_1,\ldots,x_n) \in \mathbb{R}^{nd}$ in the support of $P_X$
	\begin{equation}\label{eq:defWx}
		\begin{split}
	\boldsymbol{W}(\boldsymbol x) &= \boldsymbol{W}|\{\boldsymbol X=\boldsymbol{x}\} \sim \mathcal{N}(f(\boldsymbol{x})(m),\Sigma_{WW}(\boldsymbol x))\\
	\Sigma_{WW}(\boldsymbol x) &= (\langle f(x_i),f(x_k)\rangle_{U^\ast})_{ik} + \Sigma_{\boldsymbol{\eta}}.
		\end{split}
	\end{equation}
	(Also see \cref{sec:CondPropAppendix}.)
	To prepare an application of the law of total expectation, we prove the following \namecref{lem:CSPrep}.
	\begin{lemma}\label{lem:CSPrep}
		We can define the random variable $\boldsymbol{X}|\{\boldsymbol W = \boldsymbol{z}^\ast\}$ with measure
		\[P_{X|W=z^\ast}(\d x) = \frac{p_{W|X}(\boldsymbol  z^\ast|\boldsymbol x)}{p_W(\boldsymbol{z}^\ast)}P_X(\d \boldsymbol x)\]
		on $\supp(P_X)$ and extend the measure to the Borel algebra $\mathcal B(\R^{nd})$ such that $P_{X|W=z^\ast}(\R^{nd} \setminus \supp(P_X)) = 0$.
		
	%	and zero outside $\supp(P_X)$.
		%$p_{X|W}(\cdot|\boldsymbol{z}^\ast) \d \boldsymbol x$ are defined.
		%and $L^2(p_{X}(\cdot) \d \boldsymbol x) \subseteq L^2(p_{X|W}(\cdot|\boldsymbol{z}^\ast) \d \boldsymbol x)$.
	\end{lemma}
	
	 \begin{proof}
	 By \cref{ass:ExistenceAssumptions}, we have for all $\boldsymbol{x} \in \supp(P_X)$
	 \begin{equation}\label{eq:BoundpWX}
	 	\begin{split}
	 	0&<p_{W|X}(\boldsymbol  z^\ast|\boldsymbol x)\\
	 	&= \frac{1}{(2\pi)^{n/2}\sqrt{\underbrace{\det(\Sigma_{WW}(\boldsymbol  x))}_{\ge \delta^n}}} \underbrace{\exp\left( - \frac12 (\boldsymbol  z^\ast - f(\boldsymbol  x)(m))^\top \Sigma_{WW}(\boldsymbol  x)^{-1}(\boldsymbol  z^\ast - f(\boldsymbol  x)(m)) \right)}_{\le 1}\\
	 	&\le \frac{1}{(2\pi)^{n/2}\delta^{n/2}}.
	 	\end{split}
	 \end{equation}
	Here we use the notation $f(\boldsymbol  x)(m) = (f(x_1)(m),\ldots,f(x_n)(m))$.
	The value $p_W(\boldsymbol{z}^\ast)$ exists and is strictly positive: using \eqref{eq:BoundpWX}
	\begin{equation}\label{eq:pWbound}
		p_W(\boldsymbol z^\ast) 
		= \int p_{W|X}(\boldsymbol  z^\ast|\boldsymbol x) P_X(d\boldsymbol  x)
		\le \int \frac{1}{(2\pi)^{n/2}\delta^{n/2}} P_X(d\boldsymbol  x)
		\le \frac{1}{(2\pi)^{n/2}\delta^{n/2}}.
	\end{equation}
	Thus, $p_W(\boldsymbol z^\ast)$ is defined and $p_W( \boldsymbol z^\ast)>0$, since the integrand is positive $P_X$-almost everywhere on $\R^{nd}$. Therefore, the measure $P_{X|W=z^\ast}(\d x)$ of $\boldsymbol{X}|\{\boldsymbol W = \boldsymbol{z}^\ast\}$ can be defined on $\supp (X)$ by
	\[
	P_{X|W=z^\ast}(\d x) = \frac{p_{W|X}(\boldsymbol  z^\ast|\boldsymbol x)}{p_W(\boldsymbol{z}^\ast)}P_X(\d \boldsymbol x).
	\]
	Moreover, from \eqref{eq:pWbound} we see that the posterior law is absolute continuous w.r.t.\ $P_X$. Thus $P_{X|W=z^\ast}(\d x)$ can be extended from $\supp( P_X)$ to $\R^{nd}$ as formulated in the statement.
	%% NOT NEEDED BUT NICE BONUS
	%Again using \eqref{eq:BoundpWX} the pdf of $\boldsymbol{X}|\{\boldsymbol W = \boldsymbol{z}^\ast\}$ fulfils the bound
	%\begin{equation}\label{eq:boundPDFconditional}
	%	p_{X|W}(\boldsymbol x|\boldsymbol{z}^\ast) = \frac{p_{W|X}(\boldsymbol x|\boldsymbol  z^\ast)p_X(\boldsymbol x)}{p_{W}(\boldsymbol  z^\ast)}
	%	\le \frac 1 {(2\pi)^{n/2}\delta^{n/2} p_{W}(\boldsymbol z^\ast)} p_X(\boldsymbol x).
	%\end{equation}
	%This verifies $L^2(p_{X}(\cdot) \d \boldsymbol x) \subset L^2(p_{X|W}(\cdot|\boldsymbol{z}^\ast) \d \boldsymbol x)$. %In particular, \cref{ass:assumption} implies $f(X_i) \in L^2(p_{X|W}(\cdot|\boldsymbol{z}^\ast) \d \boldsymbol x)$.
	This completes the proof of \cref{lem:CSPrep}.
\end{proof}

For $y\in \R^d$ let $\boldsymbol{k}_{\boldsymbol{x}}(y) = (f(x_1)(k(y,\cdot)), \ldots, f(x_n)(k(y,\cdot)))^\top \in \mathbb{R}^n$.
	%By \cref{ass:assumption} the matrix $\boldsymbol{K}_{\boldsymbol{x}} + \Sigma_{\boldsymbol{\eta}}$ is positive definite for almost all $\boldsymbol{x} \in \R^{nd}$.
	By \cite[Prop. 3.13]{Eaton2007}, the conditional mean and variance of $\tilde Z(y) |\{\boldsymbol W = \boldsymbol{z}^\ast, \boldsymbol{X} = \boldsymbol{x} \}\sim \mathcal N(	\mathring{\mu}_{\boldsymbol{x}}(y), \mathring{\Sigma}_{\boldsymbol{x}}(y) )$ fulfil 
	\begin{align}\label{eq:mathringMuX}
		\mathring{\mu}_{\boldsymbol{x}}(y) &= m(y) + \boldsymbol{k}_{\boldsymbol{x}}(y)^\top \Sigma_{WW}(\boldsymbol x)^{-1} (\boldsymbol{z}^\ast - \boldsymbol{f}(\boldsymbol{x})(m)), \\ \label{eq:mathringSigmaX}
		\mathring{\Sigma}_{\boldsymbol{x}}(y) &= k(y,y) - \boldsymbol{k}_{\boldsymbol{x}}(y)^\top \Sigma_{WW}(\boldsymbol x)^{-1} \boldsymbol{k}_{\boldsymbol{x}}(y).
	\end{align}

By \cref{ass:ExistenceAssumptions}, $\Sigma_{WW}(\boldsymbol x)$ is symmetric positive definite and we obtain the $\boldsymbol x$-independent bound 
	\begin{equation}\label{eq:BoundMathringSigma}
	0\le \mathring{\Sigma}_{\boldsymbol{x}}(y)\le k(y,y).
	\end{equation}
	Also, using $0\le \mathring{\Sigma}_{\boldsymbol{x}}(y)$ and \eqref
	{eq:mathringSigmaX},
	\begin{equation}\label{eq:BoundMathringSigma2}
	 \boldsymbol{k}_{\boldsymbol{x}}(y)^\top \Sigma_{WW}(\boldsymbol x)^{-1} \boldsymbol{k}_{\boldsymbol{x}}(y) \le k(y,y).
	\end{equation}

Let \[K=\Sigma_{WW}(x)-\Sigma_\eta=\left(\langle f(x_i),f(x_k)\rangle_{U^\ast}\right)_{ik} = \left(\langle \mathrm{Riesz}^{-1} (f(x_i)),\mathrm{Riesz}^{-1}(f(x_k))\rangle_{U}\right)_{ik}.\]
Here $\mathrm{Riesz}\colon U \to U^\ast$ is the Riesz representation map.
The block matrix $\begin{pmatrix} K+\Sigma_{\boldsymbol{\eta}} & K \\ K & K\end{pmatrix}\succeq 0$ is positive semi-definite. Therefore, its Schur complement $K-K(K+\Sigma_{\boldsymbol{\eta}})^{-1}K \succeq 0$ is positive semi-definite \cite[Appendix A.5.5]{BoydVandenberghe2004}. Thus, $K(K+\Sigma_{\boldsymbol{\eta}})^{-1}K  \preceq K = KK^\dagger K$, where $(\cdot)^{\dagger}$ denotes the Moore-Penrose pseudo-inverse. 
The element $f(\boldsymbol  x)(m)$ is in the range of $K$ because
\[f(x_i)(m)=\langle \mathrm{Riesz}^{-1}f(x_i),m \rangle_U = \langle \mathrm{Riesz}^{-1}f(x_i),m_\parallel \rangle_U,\]
where $m_\parallel$ denotes the orthogonal projection in $U$ of $m$ onto $\mathrm{span}\{\mathrm{Riesz}^{-1}(f(x_k))\,|\, 1\le k\le n\}$.
Since $f(\boldsymbol  x)(m)$ is in the range of $K$, there is $v$ with $Kv = f(\boldsymbol  x)(m)$. 
Now we can estimate
\begin{equation}\label{eq:ProjRKHSBound}
\begin{split}
f(\boldsymbol  x)(m)^\top \Sigma_{WW}(\boldsymbol x)^{-1}f(\boldsymbol  x)(m)
&= v^\top \underbrace{K^\top \left(K + \Sigma_{\boldsymbol{\eta}} \right)^{-1} K}_{\preceq K = KK^\dagger K} v\\
&\le f(\boldsymbol  x)(m)^\top K^{\dagger} f(\boldsymbol  x)(m)
=\|m_\parallel\|_{U}^2 \le \|m\|_{U}^2,
\end{split}
\end{equation}

Using \eqref{eq:BoundMathringSigma2}, the Cauchy-Schwarz inequality on $\R^{n}$ for the inner product induced by $\Sigma_{WW}(\boldsymbol{x})^{-1}$, and \cref{ass:ExistenceAssumptions}, we derive the following $\boldsymbol{x}$-independent bound on $\supp{(P_X)}$:

\begin{align*}
(\mathring{\mu}_{\boldsymbol{x}}(y) - m(y))^2
&=  \left(\boldsymbol{k}_{\boldsymbol{x}}(y)^\top \Sigma^{-1}_{WW}(\boldsymbol x) (\boldsymbol{z}^\ast - \boldsymbol{f}(\boldsymbol{x})(m))\right)^2\\
&\stackrel{\text{C.S.}}{\le}
\underbrace{\left(\boldsymbol{k}_{\boldsymbol{x}}(y)^\top \Sigma_{WW}^{-1}(\boldsymbol x)\boldsymbol{k}_{\boldsymbol{x}}(y)\right)}_{\stackrel{\eqref{eq:BoundMathringSigma2}}{\le} k(y,y)}
\underbrace{\left((\boldsymbol{z}^\ast - \boldsymbol{f}(\boldsymbol{x})(m))^\top \Sigma_{WW}^{-1}(\boldsymbol x) (\boldsymbol{z}^\ast - \boldsymbol{f}(\boldsymbol{x})(m))\right)}_{\le 2(\boldsymbol{z}^\ast)^\top \Sigma_{WW}^{-1}(\boldsymbol x)\boldsymbol{z}^\ast + 2 \boldsymbol{f}(\boldsymbol{x})(m)^\top \Sigma_{WW}^{-1}(\boldsymbol x) \boldsymbol{f}(\boldsymbol{x})(m)}\\
&\le 2 k(y,y) \left(\underbrace{(\boldsymbol{z}^\ast)^\top \Sigma_{WW}^{-1}(\boldsymbol x)\boldsymbol{z}^\ast}_{\le \|\boldsymbol z^\ast\|^2/\delta} + \underbrace{\boldsymbol{f}(\boldsymbol{x})(m)^\top \Sigma_{WW}^{-1}(\boldsymbol x) \boldsymbol{f}(\boldsymbol{x})(m)}_{\stackrel{\eqref{eq:ProjRKHSBound}}{\le} \|m\|_U^2}\right)\\
&\le 2 k(y,y) \left(\frac{\|\boldsymbol z^\ast\|^2}{\delta} + \|m\|^2_U\right)
\end{align*}

Therefore, also $\mathring{\mu}_{\boldsymbol{x}}(y)^2$
%\[
%\mathring{\mu}_{\boldsymbol{x}}(y)^2
%= (\mathring{\mu}_{\boldsymbol{x}}(y) - m(y))^2
%+2 |\mathring{\mu}_{\boldsymbol{x}}(y) - m(y)||m(y)| + |m(y)|^2
%\]
has an $\boldsymbol{x}$-independent bound on $\supp(P_X)$, which we denote by $C(y)$.
Using \cref{lem:CSPrep} and \eqref{eq:BoundMathringSigma}, by the law of total expectation
	
	\begin{align*}
	\mathbb{E}[\mathring{Z}(y)^2]
	&= \mathbb{E}[\tilde{Z}(y)^2|\{\boldsymbol W=\boldsymbol z^\ast\}]
	= \int \mathbb{E}[\tilde{Z}(y)^2|\{\boldsymbol W=\boldsymbol z^\ast,\boldsymbol X=\boldsymbol  x\}] 
	P_{X|W=z^\ast}(\d x)\\
	&= \int \left(\mathring{\mu}_{\boldsymbol{x}}(y)^2+\mathring{\Sigma}_{\boldsymbol{x}}(y)\right) P_{X|W=z^\ast}(\d x)\\
	&\le 
	\int (C(y) + k(y,y)) P_{X|W=z^\ast}(\d x)
	=C(y) + k(y,y).
	\end{align*}
Thus, the first two moments of $\mathring{Z}(y)$ exist for every $y\in \R^{d}$. 

We argue that $(\mathring{Z}(y))_{y\in \R^{d}}$ constitutes a stochastic process by applying the Kolmogorov extension theorem \cite{Rao1995, Dudley2002,billingsley1995probability}: for any finite collection $Y = (y_1, \ldots, y_l)^\top \in (\mathbb{R}^d)^l$, consider the random vector $\tilde{Z}(Y) = (\tilde{Z}(y_1), \ldots, \tilde{Z}(y_l))^\top \in \mathbb{R}^l$.
Similarly to the case $l=1$ considered in \eqref{eq:mathringMuX},\eqref{eq:mathringSigmaX}, the conditional mean and covariance of $\tilde Z(Y) |\{\boldsymbol W = \boldsymbol{z}^\ast, \boldsymbol{X} = \boldsymbol{x} \}\sim \mathcal N(	\mathring{\mu}_{\boldsymbol{x}}(Y), \mathring{\Sigma}_{\boldsymbol{x}}(Y) )$ fulfil 
\begin{align}\label{eq:mathringYMuX}
	\mathring{\mu}_{\boldsymbol{x}}(Y) &= m(Y) + \boldsymbol{k}_{\boldsymbol{x}}(Y)^\top \Sigma_{WW}(\boldsymbol x)^{-1} (\boldsymbol{z}^\ast - \boldsymbol{f}(\boldsymbol{x})(m)), \\ \label{eq:mathringYSigmaX}
	\mathring{\Sigma}_{\boldsymbol{x}}(Y) &= k(Y,Y) - \boldsymbol{k}_{\boldsymbol{x}}(Y)^\top \Sigma_{WW}(\boldsymbol x)^{-1} \boldsymbol{k}_{\boldsymbol{x}}(Y).
\end{align}
Here $m(Y) = (m(y_1),\ldots,m(y_l))$, $k(Y,Y) = (k(y_i,y_j))_{i,j}$, $\boldsymbol{k}_{\boldsymbol{x}}(Y) = (f(x_j)(k(y_i,\cdot)))_{i,j}$.
%Let us extend the measure $p_{X\vert{}W}(\cdot \vert{}\boldsymbol{z}^\ast) \mathrm{d}\boldsymbol{x}$ defined in \cref{lem:CSPrep} from the support of $P_X$ to a measure $P_{X|W=z^\ast}$ on the Borel algebra $\mathcal B(\R^{nd})$ such that $P_{X|W=z^\ast}(\R^{nd} \setminus \mathrm{Support}(P_X)) = 0$.
Integrating the conditional Gaussian measure $\mathcal N(\mathring{\mu}_{\boldsymbol{x}}(Y), \mathring{\Sigma}_{\boldsymbol{x}}(Y) )$ against $P_{X|W=z^\ast}$ defines the probability measure
\begin{equation}\label{eq:defNu}
\nu_Y(B) = \int_{\mathbb{R}^{nd}} \mathcal N(\mathring{\mu}_{\boldsymbol{x}}(Y), \mathring{\Sigma}_{\boldsymbol{x}}(Y) )(B) \, P_{X|W=z^\ast}(\d x) \quad \text{for } B \in \mathcal{B}(\mathbb{R}^l)
\end{equation}
on $(\mathbb{R}^l, \mathcal{B}(\mathbb{R}^l))$, where $\mathcal{B}(\mathbb{R}^l)$ denotes the Borel algebra on $\mathbb{R}^l$.
We see that the probability measures $\{\nu_Y\}_{Y \subset \mathbb{R}^d, |Y| < \infty}$ fulfil the symmetry condition of the Kolmogorov extension theorem. The compatibility with projections follows from the marginalisation property of multivariate normals applied in the integrand of \eqref{eq:defNu}.
Thus, the Kolmogorov extension theorem guarantees that $(\mathring{Z}(y))_{y\in \R^{d}}$ constitutes a stochastic process.
\end{proof}

For further analysis (not computations), let us prove series expansions of the first two moments of $\mathring{Z}$ in the variance $\Sigma_{\boldsymbol{\eps}}$. 

\begin{proposition}\label{prop:SeriesZRingMoments}
Let $y \in \R^d$.
Consider the family of normal densities $p_{W|X}(z^\ast|\boldsymbol{x})$ given in \eqref{eq:BoundpWX}, mean $\mathring{\mu}_{\boldsymbol{x}}(y)$ and covariance $\mathring{\Sigma}_{\boldsymbol{x}}(y)$ given in \eqref{eq:mathringMuX}, \eqref{eq:mathringSigmaX}.
Assume that the family of functionals $f(y)$ is 4 times continuously differentiable w.r.t.\ $y$. Further assume that all derivatives w.r.t.\ ${\boldsymbol{x}} \in \R^{nd}$ of order 1,2,3,4 of $p_{W|X}(z^\ast|{\boldsymbol{x}})$, $\mathring{\mu}_{\boldsymbol{x}}(y)$, $\mathring{\Sigma}_{{\boldsymbol{x}}}(y)$ exist and are bounded independently of ${\boldsymbol{x}}$.
Assume for simplicity that $\Sigma_{\boldsymbol{\eps}} = \mathrm{diag}(\sigma^2,\ldots,\sigma^2)$ for $\sigma>0$ and that the smallest eigenvalue of $\Sigma_{WW}(x)$ is bounded below by $\delta >0$ for all $x \in \R^{nd}$, i.e.\ \cref{ass:ExistenceAssumptions} holds globally.
Then, as $\sigma\to 0$, the first two moments of $\mathring{Z}$ fulfil the series expansion
\begin{align*}
	\mathbb{E}[\mathring{Z}(y)] &= \mathring{\mu}_{y^\ast}(y) + \frac{\sigma^2}{2} \left( \Delta_{\tilde x} \mathring{\mu}_{\tilde x}(y) + 2 \nabla_{\tilde x} \mathring{\mu}_{\tilde x}(y) \cdot \nabla_{\tilde x} \log p_{W|X}(z^\ast|\tilde x) \right)\bigg|_{\tilde x=y^\ast} + \mathcal{O}(\sigma^4)\\
	\mathbb{E}[\mathring{Z}^2(y)] &=  h(y^\ast) + \frac{\sigma^2}{2} \left( \Delta_{\tilde x} h(\tilde x) + 2 \nabla_{\tilde x} h(\tilde x) \cdot \nabla_{\tilde x} \log p_{W|X}(z^\ast|\tilde x) \right)\bigg|_{\tilde x=y^\ast} + \mathcal{O}(\sigma^4)
\end{align*}
with $h(\tilde x) = \mathring{\mu}_{\tilde x}(y)^2 + \mathring{\Sigma}_{\tilde x}(y)$.
\end{proposition}

\begin{proof}
	As by \cref{prop:mathringZMoments}, the first two moments are finite.
	We continue using the definitions of the proof of \cref{prop:mathringZMoments}, i.e.\ $X = y^\ast-\eps \sim \mathcal N (y^\ast,\Sigma_{\eps})$, $W=f(X)(\tilde Z) + \eta$, and $p_{W|X}(\cdot|x)$ denotes the probability density of the normal random variable in \eqref{eq:defWx}.
	
	By the multivariate Taylor theorem, for any $x \in \R^{nd}$
	
	\begin{equation}\label{eq:pWXTaylor}
		\begin{split}
			p_{W|X}(z^\ast|x)
			%&= p_{W|X}(z^\ast|y^\ast)
			%+ \sum_{1\le |\alpha| \le 3}\frac{1}{\alpha!}\left( D_{\tilde x}^\alpha|_{\tilde x=y^\ast} p_{W|X}(z^\ast|\tilde x) \right)(x-y^\ast)^\alpha\\
			%&+ \sum_{|\beta| = 4} \frac{4}{\beta!} \int_{0}^{1} (1-t)^{3}
			%\left(D^\beta_{\tilde{x}}|_{\tilde x = y^\ast+t(x-y^\ast)} p_{W|X}(z^\ast|\tilde %x)\right)\d t \cdot  (x-y^\ast)^\beta\\
			&= p_{W|X}(z^\ast|y^\ast)
			+ \sum_{1\le |\alpha| \le 3}\frac{1}{\alpha!}\left( D_{\tilde x}^\alpha|_{\tilde x=y^\ast} p_{W|X}(z^\ast|\tilde x) \right)(x-y^\ast)^\alpha\\
			&+ \sum_{|\beta| = 4} \frac{M_\beta(x-y^\ast)}{\beta!}(x-y^\ast)^\beta
		\end{split}
	\end{equation}
	where by the assumptions for $|\beta|=4$
	\[
	M_\beta(x-y^\ast) = 4\int_{0}^{1} (1-t)^{3} \left(D^\beta_{\tilde{x}}|_{\tilde x = y^\ast+t(x-y^\ast)} p_{W|X}(z^\ast|\tilde x)\right) \d t
	\]
	exists and is bounded by $M = \mathrm{sup}_{|\beta|=4, \tilde x \in \R^{nd}} |D^\beta_{\tilde{x}} p_{W|X}(z^\ast|\tilde x)|$ independently of $x$.
Here, we use multi-indices notation: for $\alpha \in \N^{nd}$, 
\[
|\alpha |=\alpha _{1}+\cdots +\alpha _{nd},\quad 
\alpha !=\alpha _{1}!\cdots \alpha _{nd}!,\quad 
{ {x}}^{\alpha }=x_{1}^{\alpha _{1}}\cdots x_{nd}^{\alpha _{nd}},\quad
D^{\alpha }_{\tilde x}={\frac {\partial ^{\alpha _{1}+\ldots +\alpha _{nd}}}{\partial \tilde x_{1}^{\alpha _{1}}\cdots \partial \tilde  x_{nd}^{\alpha _{nd}}}}.
\]
The notation $ D^\alpha_{\tilde x} |_{\tilde x = y^\ast}$ means that the derivative is computed at $\tilde x=y^\ast$.
%The bound $M = \mathrm{sup}_{|\beta|=4, \tilde x \in \R^{nd}} |D^\beta_{\tilde{x}} p_{W|X}(z^\ast|\tilde x)|$ exists by assumption.
By the law of total expectation, applying $\mathbb{E}$ to \eqref{eq:pWXTaylor} yields
\begin{align*}
p_W(z^\ast)
& = \mathbb{E}[p_{W|X}(z^\ast|X)]\\
&=p_{W|X}(z^\ast|y^\ast)
+ \sum_{|\alpha|=2}\frac{1}{\alpha!}\left( D_{\tilde x}^\alpha|_{\tilde x=y^\ast} p_{W|X}(z^\ast|\tilde x) \right)\mathbb{E}[(X-y^\ast)^\alpha]\\
&+ \sum_{|\beta| = 4}\frac1{\beta!} \underbrace{\mathbb E \left[M_\beta(X-y^\ast)(X-y^\ast)^\beta\right]}_{| \cdot | \le M \mathbb E[|(X-y^\ast)^\beta|]}.
\end{align*}

Here we have used that $\mathbb{E}[(X-y^\ast)^\alpha]=0$ when $|\alpha|$ is odd (symmetry of normal distribution). Notice that the expressions $\mathbb{E}[(X-y^\ast)^\alpha]$ are elements of the covariance matrix $\Sigma_{\boldsymbol \eps}$ for $|\alpha|=2$. For $|\alpha|=4$ elements are related to the Kurtosis tensor with known expressions for the normal distribution.
For $\Sigma_{\boldsymbol{\eps}} = \mathrm{diag}(\sigma^2,\ldots,\sigma^2)$ the expression simplifies to
\begin{equation}\label{eq:pWSeries}
	\begin{split}
p_W(z^\ast)
&= \mathbb{E}[p_{W|X}(z^\ast|X)]\\
&=p_{W|X}(z^\ast|y^\ast)
+ \frac{\sigma^2}{2} \Delta_{\tilde x}|_{\tilde x=y^\ast} p_{W|X}(z^\ast|\tilde x)
+ \mathcal{O}(\sigma^4)
	\end{split}
\end{equation}
Here $\Delta$ denotes the Laplacian $\Delta_{\tilde x} = \sum_{j=1}^{nd} \frac{\p^2}{\p \tilde{x}_j^2}$. % and we have bounded the coefficient of $\sigma^4$ by the expressions for the absolute moments
Now consider $g(x) = \mathring{\mu}_x(y) p_{W|X}(z^\ast|x)$. We repeat the calculation above with $g$ substituting $p_{W|X}(z^\ast|x)$. This yields
\begin{equation}\label{eq:GSeries}
	\mathbb{E}[g(X)]
	=g(y^\ast)
	+ \frac{\sigma^2}{2} \Delta_{\tilde x}|_{\tilde x=y^\ast} g(\tilde x)
	+\mathcal{O}(\sigma^4)
\end{equation}
%The coefficient of $\sigma^4$ is bounded by $G \frac{(nd)^2}{8}$, where $G$ is the bound for the fourth derivatives of $g$, which exists by assumption.
By the law of total expectation, we have
\begin{equation}\label{eq:TotalExpectationZRing}
	\begin{split}
	\mathbb{E}[\mathring{Z}(y)]
	&= \mathbb{E}[\tilde{Z}(y)|\{\boldsymbol W=\boldsymbol z^\ast\}]
	= \int \mathbb{E}[\tilde{Z}(y)|\{\boldsymbol W=\boldsymbol z^\ast,\boldsymbol X=\boldsymbol  x\}] p_{X|W}(\boldsymbol x|\boldsymbol{z}^\ast)\d \boldsymbol x\\
	&= \int \mathring{\mu}_{\boldsymbol{x}}(y) \frac{p_{W|X}(z^\ast|x)}{p_W(z^\ast)} p_X(x)\d x
	= \frac{\mathbb{E}[g(X)]}{p_W(z^\ast)}
	\end{split}
\end{equation}
%Plugging the explicit probability density formula (normal distribution) $p_{W|X}(z^\ast|x)$ into the expressions \eqref{eq:pWSeries}, \eqref{eq:GSeries}, and the plugging these into \eqref{eq:TotalExpectationZRing}, the expression can be expanded in $\sigma$ using a computer algebra system (CAS).
Substituting using \eqref{eq:pWSeries}, \eqref{eq:GSeries} into \eqref{eq:TotalExpectationZRing} and expanding yields
\begin{equation}\label{eq:TotalExpectationZRingTaylor}
	\begin{split}
\mathbb{E}[\mathring{Z}(y)]
	&= \frac{g(y^\ast) + \frac{\sigma^2}{2} \Delta_{\tilde x}|_{\tilde x=y^\ast} g(\tilde x) + \mathcal{O}(\sigma^4)}{p_{W|X}(z^\ast|y^\ast) + \frac{\sigma^2}{2} \Delta_{\tilde x}|_{\tilde x=y^\ast} p_{W|X}(z^\ast|\tilde x) + \mathcal{O}(\sigma^4)} \\
	%&= \frac{1}{p_{W|X}(z^\ast|y^\ast)} \left( g(y^\ast) + \frac{\sigma^2}{2} \Delta_{\tilde x}|_{\tilde x=y^\ast} g(\tilde x) \right) \left( 1 - \frac{\sigma^2}{2} \frac{\Delta_{\tilde x}|_{\tilde x=y^\ast} p_{W|X}(z^\ast|\tilde x)}{p_{W|X}(z^\ast|y^\ast)} \right) + \mathcal{O}(\sigma^4) \\
	&= \frac{g(y^\ast)}{p_{W|X}(z^\ast|y^\ast)} + \frac{\sigma^2}{2} \left( \frac{\Delta_{\tilde x}|_{\tilde x=y^\ast} g(\tilde x)}{p_{W|X}(z^\ast|y^\ast)} - \frac{g(y^\ast) \Delta_{\tilde x}|_{\tilde x=y^\ast} p_{W|X}(z^\ast|\tilde x)}{p_{W|X}(z^\ast|y^\ast)^2} \right) + \mathcal{O}(\sigma^4).
	\end{split}
\end{equation}

Applying the product rule for the Laplacian, $\Delta (uv) = (\Delta u) v + u (\Delta v) + 2 \nabla u \cdot \nabla v$ to $g(\tilde x) = \mathring{\mu}_{\tilde x}(y) p_{W|X}(z^\ast|\tilde x)$
\begin{equation*}
	\Delta_{\tilde x} g(\tilde x) = p_{W|X}(z^\ast|\tilde x) \Delta_{\tilde x} \mathring{\mu}_{\tilde x}(y) + \mathring{\mu}_{\tilde x}(y) \Delta_{\tilde x} p_{W|X}(z^\ast|\tilde x) + 2 \nabla_{\tilde x} \mathring{\mu}_{\tilde x}(y) \cdot \nabla_{\tilde x} p_{W|X}(z^\ast|\tilde x).
\end{equation*}

Substitution into \eqref{eq:TotalExpectationZRingTaylor} using $\nabla_{\tilde x} \log p_{W|X}(z^\ast|\tilde x) = \frac{\nabla_{\tilde x} p_{W|X}(z^\ast|\tilde x)}{p_{W|X}(z^\ast|\tilde x)}$ yields
\begin{equation}\label{eq:FirstMomentResult}
	\mathbb{E}[\mathring{Z}(y)] = \mathring{\mu}_{y^\ast}(y) + \frac{\sigma^2}{2} \left( \Delta_{\tilde x} \mathring{\mu}_{\tilde x}(y) + 2 \nabla_{\tilde x} \mathring{\mu}_{\tilde x}(y) \cdot \nabla_{\tilde x} \log p_{W|X}(z^\ast|\tilde x) \right)\bigg|_{\tilde x=y^\ast} + \mathcal{O}(\sigma^4).
\end{equation}

Similarly, to evaluate the second moment, we define
\[h(\tilde x) = \mathbb{E}[\tilde{Z}(y)^2|\{\boldsymbol W=\boldsymbol z^\ast,\boldsymbol X=\boldsymbol x\}] = \mathring{\mu}_{\tilde x}(y)^2 + \mathring{\Sigma}_{\tilde x}(y).\]
Following the same quotient expansion for $\mathbb{E}[\mathring{Z}^2(y)] = \frac{\mathbb{E}[h(X) p_{W|X}(z^\ast|X)]}{p_W(z^\ast)}$, we deduce:
\begin{equation}\label{eq:SecondMomentResult}
	\mathbb{E}[\mathring{Z}^2(y)] = h(y^\ast) + \frac{\sigma^2}{2} \left( \Delta_{\tilde x} h(\tilde x) + 2 \nabla_{\tilde x} h(\tilde x) \cdot \nabla_{\tilde x} \log p_{W|X}(z^\ast|\tilde x) \right)\bigg|_{\tilde x=y^\ast} + \mathcal{O}(\sigma^4).
\end{equation}

\end{proof}
 
\begin{figure}
\begin{center}
\includegraphics[width=0.5\textwidth]{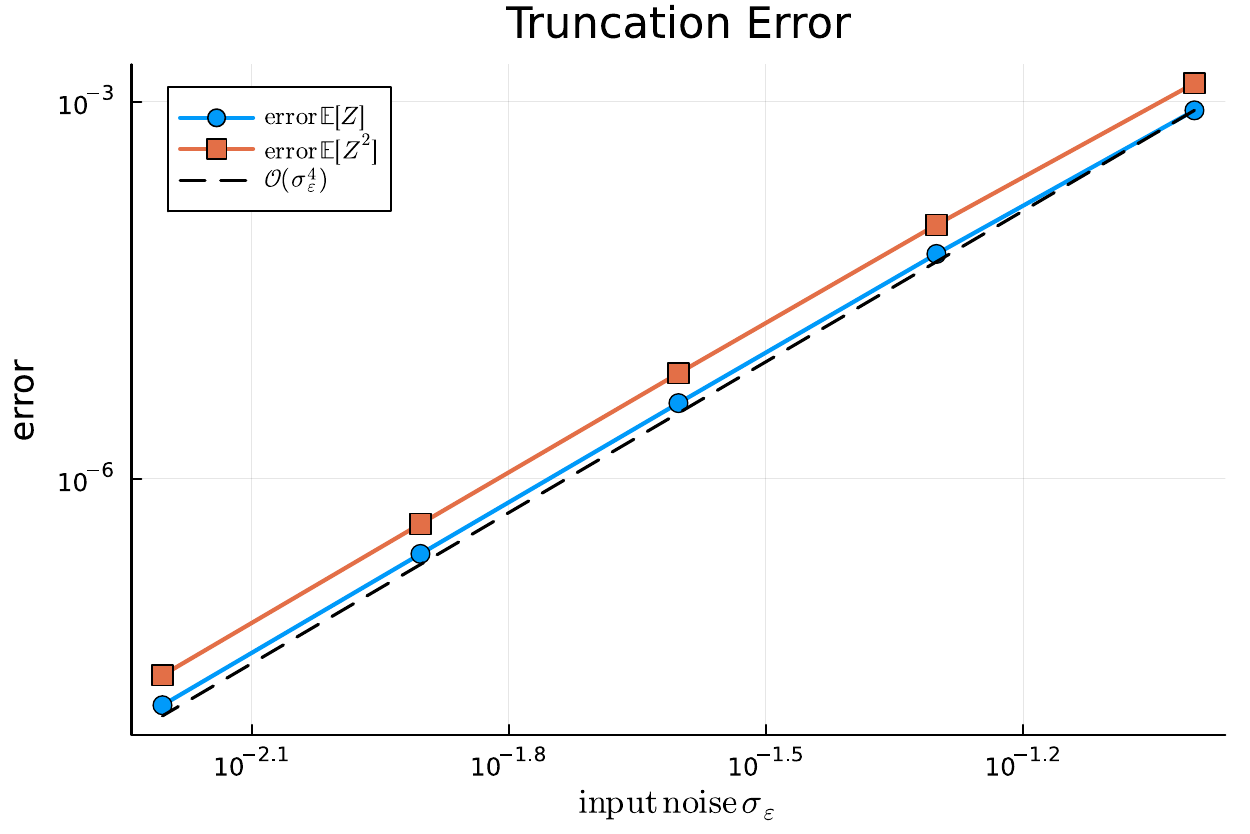}
\end{center}
\caption{Numerical test of truncation error in \cref{prop:SeriesZRingMoments}.}\label{fig:experimentTruncationError}
\end{figure}

\Cref{fig:experimentTruncationError} plots the truncation error of the series expansion in \cref{prop:SeriesZRingMoments} in an experiment with a point observation and derivative observation with varying input noise: $y_1^\ast = 0.2$, point value $z_1^\ast=0.5$, output noise $\sigma_{\eta_1} = 0.2$, $y_2^\ast = 1.2$, derivative value $z_2^\ast=0.8$, output noise $\sigma_{\eta_2} = 0.3$. The first two moments are compared at $y=0.6$. The reference values for the moments were obtained via numerical quadrature of \eqref{eq:TotalExpectationZRing} (with $h$ replacing $\mathring \mu_x$ in \eqref{eq:TotalExpectationZRing} for second moments). The experiment confirms 4th-order convergence of both moment approximations.

\section{Statement of the main theorems}\label{sec:MainThmStatements}

\subsection{Definitions}

Consider the Gaussian random vector
\[\boldsymbol{A} = \left(f(y_1^\ast)(\tilde Z)- z_1^\ast + \eta_1, \ldots, f(y_n^\ast)(\tilde Z)- z_n^\ast + \eta_n\right)^\top\]
with mean and covariance matrix
\begin{equation}\label{eq:aSigmaAADef}
	\boldsymbol{a} = \mathbb{E}[\boldsymbol A] = (f(y_1^\ast)(m)- z_1^\ast, \ldots, f(y_n^\ast)(m)- z_n^\ast)^\top 
	\quad
	\Sigma_{\boldsymbol{A}\boldsymbol{A}} = \left(\left\langle f(y_i),f(y_k) \right\rangle_{U^\ast}\right)_{i,k} + \Sigma_{\boldsymbol{\eta}}.
	%  := \Sigma_{WW}(\boldsymbol{y}^\ast)
\end{equation}
%with $\boldsymbol y^\ast = (y_1^\ast,\ldots,y_n^\ast)$ and $\Sigma_{WW}$ from \cref{ass:assumptionGlobal}. 
Recall that $\Sigma_{\boldsymbol{A}\boldsymbol{A}}$ is symmetric positive definite by \cref{ass:assumptionGlobal}.
%The matrix $\Sigma_{\boldsymbol{A}\boldsymbol{A}} \in \R^{n \times n}$ has entries
%\begin{equation}\label{eq:SigmaAA}
%(\Sigma_{\boldsymbol{A}\boldsymbol{A}})_{ij} = f(y_i^\ast)_{[1]} f(y_j^\ast)_{[2]}(k(\cdot,\cdot)) + (\Sigma_{\boldsymbol{\eta}})_{ij},
%\end{equation}
%where $f(y^\ast)_{[i]}$ denotes an application of $f(y^\ast)$ to a multi-input function w.r.t.\ the input $i$, i.e.
%\[
%f(y_i^\ast)_{[1]} f(y_k^\ast)_{[2]}(k(\cdot,\cdot))
%= f(y_i^\ast) \left(y \mapsto f(y_k^\ast)(y' \mapsto k(y,y')) \right).
%\]
To a block vector $\boldsymbol{b} = \begin{pmatrix}
	b_1^\top, & \ldots & b_n^\top
\end{pmatrix}^\top \in (\R^d)^n \cong \R^{nd}$
we consider the block-diagonal matrix $B(\boldsymbol{b})$ with row vectors as block elements:
\[B(\boldsymbol{b}) =\begin{pmatrix}
	b_1^\top & \\
	& b_2^\top & \\
	&  & \ddots \\
	&  & & b_n^\top 
\end{pmatrix} \in (\R^d)^{n\times n} \cong \R^{n \times nd}.\]

Also define the vector of linear functionals 
\[\boldsymbol{f}' = (\nabla f(y_1^\ast)(\cdot), \ldots, \nabla f(y_n^\ast)(\cdot))^\top \in ((U^\ast)^d)^n \cong (U^\ast)^{dn}\]
and the block matrix $\boldsymbol{K}' \in \R^{nd \times n}$ with the following column vectors block elements
\begin{equation}\label{eq:DefKDash}
	K'_{ik} = \nabla f(y_i^\ast)_{[1]} f(y_k^\ast)_{[2]}(k(\cdot,\cdot)) \in \R^{d\times 1}
\end{equation}
The bracketed subscripts denote on which input argument a functional is acting, i.e.
\[
K'_{ik} = \nabla f(y_i^\ast)_{[1]} f(y_k^\ast)_{[2]}(k(\cdot,\cdot))
= \nabla f(y_i^\ast) (y \mapsto f(y_k^\ast)(y'\mapsto (k(y,y')))).
\]
Moreover, define
\[\boldsymbol{c}\colon \R^d \to \R^n \quad \text{with\, components}\quad c_i(y)= f(y_i^\ast)_{[1]}(k(\cdot,y)).\]

\subsection{Main theorems}

The following theorems hold true under \cref{ass:assumptionGlobal}. Recall the defining equation for $S$
\begin{equation}\label{eq:defSRecall}
S(y) = \tilde Z(y) \mid \{ f(y_i^\ast)(\tilde Z) - \eps_i^\top \nabla f(y_i^\ast)(\mathbb E[S]) - z_i^\ast + \eta_i = 0 \}_{i=1}^n.
\end{equation}
Indeed, $S$ exists without any further assumptions.
\begin{theorem}[Existence]\label{thm:SExists}
	A Gaussian process $S$ fulfilling \eqref{eq:defSRecall} exists.
\end{theorem}

\begin{theorem}[Compute $S$]\label{thm:MAIN} Assume that the following recursive sequence in $\R^{nd}$ converges to $\boldsymbol{b}^{[\infty]} \in \R^{nd}$: % = \begin{pmatrix} b_1^{[\infty]}, & \ldots & b_n^{[\infty]}$:
	\begin{equation}\label{eq:bSequenceThm}
	\boldsymbol{b}^{[-1]} = 0, \qquad 
	\boldsymbol{b}^{[j+1]} = \boldsymbol{f}'(m) - \boldsymbol{K}' \left(\Sigma_{\boldsymbol{A}\boldsymbol{A}} + B(\boldsymbol{b}^{[j]}) \Sigma_{\boldsymbol{\eps}} B(\boldsymbol{b}^{[j]})^\top\right)^{-1} \boldsymbol{a}, \quad j \ge -1.
	\end{equation}
	
Then there is a Gaussian process $S \sim \mathcal{N}(m^{[\infty]},k^{[\infty]})$ fulfilling \eqref{eq:defSRecall}
with
\begin{equation}\label{eq:SDistributionThm}
	\begin{split}
		m^{[\infty]}	&= m - \boldsymbol{c}(\cdot)^\top \left(\Sigma_{\boldsymbol{A}\boldsymbol{A}} + B(\boldsymbol{b}^{[\infty]}) \Sigma_{\boldsymbol{\eps}} B(\boldsymbol{b}^{[\infty]})^\top\right)^{-1} \boldsymbol{a}\\
		k^{[\infty]}(y,y') &= 
		k(y,y') - \boldsymbol{c}(y)^\top \left(\Sigma_{\boldsymbol{A}\boldsymbol{A}} + B(\boldsymbol{b}^{[\infty]}) \Sigma_{\boldsymbol{\eps}}B(\boldsymbol{b}^{[\infty]})^\top\right)^{-1} \boldsymbol{c}(y').
	\end{split}
\end{equation} 
	
\end{theorem}

\begin{theorem}[Existence and uniqueness of $S$]\label{thm:SComputeExistUnique}
	Let $G'$ denote the covariance matrix of $\boldsymbol f'(\tilde Z)$ and let
	\[
	L = \frac{2\|G'\|_2^{1/2}\|\Sigma_{\boldsymbol A\boldsymbol A}^{-1/2}\boldsymbol a\|_2}{\lambda_{\min}(\Sigma_{\boldsymbol A\boldsymbol A})^{1/2}}  \|\Sigma_{\boldsymbol\eps}\|_2^{1/2}.
	\]
	If $L<1$ (i.e.\ small enough input noise $\|\Sigma_{\boldsymbol\eps}\|_2$), then the iteration \eqref{eq:bSequenceThm} converges and the GP $S \sim \mathcal{N}(m^{[\infty]},k^{[\infty]})$
	fulfilling \eqref{eq:defSRecall} is unique in distribution with $m^{[\infty]}$, $k^{[\infty]}$ given in \eqref{eq:SDistributionThm}.
\end{theorem}

\begin{remark}
When $f(y)(\cdot) = \mathrm{eval}_y(\cdot) \in U^\ast$ denotes the evaluation functional at $y \in \R^d$, then $S$ of \cref{thm:MAIN} solves the GP interpolation problem for noisy point observations at noisy input locations. This recovers the setting that McHutchon and Rasmussen considered in \cite{McHutchonNIPS2011,McHutchonThesis}.
\end{remark}

\begin{remark}
%$\Sigma_{\boldsymbol{A}} = 0$ in \eqref{eq:SDistributionThm} recovers standard formulas for Gaussian process regression.
For $j=-1$ we have $B(\boldsymbol{b}^{[-1]}) =0$. Therefore, $m^{[-1]}$, $k^{[-1]}$ of \eqref{eq:SDistributionThm} recover standard formulas for Gaussian process regression, where input noise is ignored.
\end{remark}

\subsection{Computational aspects}\label{sec:ComputationalRemarks}

The computational costs of computing mean predictions and covariance predictions using $S$ split into online and offline costs (training costs). The online costs consist of evaluating \eqref{eq:SDistributionThm}, which are structurally the same formulas as standard, input-noise-free Gaussian process regressions \cite{rasmussen2006gaussian}. 

Computing the sequence \eqref{eq:bSequenceThm} is performed in the training phase (offline). %, while for predictions based on the GP model the expressions \eqref{eq:SDistributionThm} are evaluated.
In a fully general setting, \eqref{eq:bSequenceThm} requires solving an $n$-dimensional linear system in every iteration step at a computational cost of $\mathcal{O}(n^3)$ occurring offline. Iterative solvers can be used, since excellent guesses are available via previous iterates. Default iterative solvers reduce the complexity to $\mathcal{O}(qn^2)$, where $q$ is the number of iterates. Moreover, the update formulas resemble typical GP regression formulas in their structure and task-optimised iterative solvers are available \cite{GPyTorch}.

When the kernel bandwidth is limited, $\boldsymbol{f}'(m)$, $\boldsymbol{K}'$ break into blocks and $\boldsymbol{K}'$ becomes sparse. Also, $\Sigma_{\boldsymbol{\eps}}$ has block structure, when noise at different observations is uncorrelated or only observations at close input locations are correlated. $\Sigma_{\boldsymbol{\eps}}$ is even diagonal, if noise in each input direction is uncorrelated. This does not only reduce costs in constructing the matrices, but also allows block-wise independent updates in \eqref{eq:bSequenceThm}, making the computational structure highly parallel. 

Notice that the offline iteration updates \eqref{eq:bSequenceThm}, and the mean and covariance formulas \eqref{eq:SDistributionThm} are structurally equivalent to standard GP regression formulas. Therefore, various computational methods from the literature appear applicable in our context, including inter-domain sparse approximations \cite{InterDomainGP}, random Fourier feature approximations \cite{RahimiNIPS2007,Solin2020}, or Kalman filtering techniques \cite{Hartikainen2010,pfortner2025computation}. However, a thorough exploration in our context is postponed to future work.

%Let us compare the computation of $S$ to computation of second order approximations of moments of $\mathring{Z}$ via \cref{prop:SeriesZRingMoments}:
For comparison, when using the moments formulas in \cref{prop:SeriesZRingMoments}, all costs occur online and every evaluation of moments requires evaluations of 4th derivatives of large expressions in the kernel $k$. Notice that \cref{prop:SeriesZRingMoments} only shows the formulas for the simple case of fully uncorrelated input noise, while the general case would require the computations of traces of $nd\times nd$-dimensional Hessians, with each entry requiring up to 4th-order kernel derivatives. All this is required online. This strongly suggests that computations via $S$ (\cref{thm:MAIN}) are cheaper and more stable.

\section{Proof of main theorems (Existence, uniqueness, and computation of $S$)}\label{sec:proofsMain}

We will first prove \cref{thm:MAIN} by proving a theorem (\cref{thm:ZjConvergence}), which allows us to compute $S$ and relies on the construction of a GP sequence $Z^{[j]}$ based on the sequence $b^{[j]}$ in \eqref{eq:bSequenceThm}.
We will then discuss the convergence of $b^{[j]}$ and prove the existence of $S$ irrespective of the convergence of $b^{[j]}$ (\cref{prop:bConvergence}). This will imply \cref{thm:SExists}. Additionally, \cref{prop:bConvergence} will reveal sufficient conditions for $S$ to be unique and for $b^{[j]}$ to converge. This will imply \cref{thm:SComputeExistUnique}.

\subsection{Approximating GP sequence $Z^{[j]}$ for $S$}\label{sec:PrepMainThmProof}

In the setting of \cref{sec:Setting}, define the following sequence $Z^{[j]}$ of stochastic processes that will be used to approximate $S$:
\begin{equation}\label{eq:DefZj}
	\begin{split}
		Z^{[0]}(y) &= \tilde Z(y) \mid \{ f(y_i^\ast)(\tilde Z) - z_i^\ast + \eta_i = 0 \}_{i=1}^n\\
		Z^{[j+1]}(y) &= \tilde Z(y) \mid \{ f(y_i^\ast)(\tilde Z) - \eps_i^\top \nabla f(y_i^\ast)(\mathbb E[Z^{[j]}]) - z_i^\ast + \eta_i = 0 \}_{i=1}^n, \quad j=0,1,2,\ldots.
	\end{split}
\end{equation}

Notice that each $Z^{[j]}$ is a GP $Z^{[j]} \sim \mathcal{N}(m^{[j]},k^{[j]})$.
We compute expressions for the mean $m^{[j]}$ and covariance $k^{[j]}$.
Let
\begin{equation}\label{eq:bDef}
b_i^{[j]} = \nabla f(y_i^\ast)(m^{[j]}) \in \R^d, \quad i=1,\ldots,n.
\end{equation}
Write them into a block-vector and block-diagonal matrix as follows:
\begin{equation}\label{eq:BNotation}
\boldsymbol{b}^{[j]} = \begin{pmatrix}
	b_1^{[j]}\\ \vdots \\ b_n^{[j]}
\end{pmatrix} \in \R^{nd}
\qquad
B^{[j]} = B(\boldsymbol{b}^{[j]}) =\begin{pmatrix}
	(b_1^{[j]})^\top & \\
	& (b_2^{[j]})^\top & \\
	&  & \ddots \\
	&  & & (b_n^{[j]})^\top 
\end{pmatrix}\in \R^{n \times nd}.
\end{equation}

\begin{proposition}\label{prop:UpdateFormulas} The vectors $\boldsymbol{b}^{[j]}$ as defined in \eqref{eq:bDef},\eqref{eq:BNotation} can be computed from the recursion
\begin{equation}\label{eq:bSequenceLemma}
	\boldsymbol{b}^{[0]} = \boldsymbol{f}'(m) - \boldsymbol{K}' \Sigma_{\boldsymbol{A}\boldsymbol{A}}^{-1} \boldsymbol{a}, \quad 
	\boldsymbol{b}^{[j+1]} = \boldsymbol{f}'(m) - \boldsymbol{K}' \left(\Sigma_{\boldsymbol{A}\boldsymbol{A}} + B^{[j]} \Sigma_{\boldsymbol{\eps}} (B^{[j]})^\top\right)^{-1} \boldsymbol{a}.
\end{equation}
Consider $\boldsymbol{c}\colon \R^d \to \R^n$ with $c_i(y)= f(y_i^\ast)_{[1]}(k(\cdot,y))$.
%where $f(y_i^\ast)_{[1]}(k(\cdot,y))$ means that the functional $f(y_i^\ast)$ acts on the first input of $k(\cdot,y)$.
The mean functions of the GPs $Z^{[j]} \sim \mathcal{N}(m^{[j]},k^{[j]})$ of \eqref{eq:DefZj} are given by
\begin{equation}\label{eq:recursionMeanLemma}
	\begin{split}
		m^{[0]} & = m - \boldsymbol{c}(\cdot)^\top \Sigma_{\boldsymbol{A}\boldsymbol{A}}^{-1} \boldsymbol{a}
		\\ 
		m^{[j+1]} &= m - \boldsymbol{c}(\cdot)^\top \left(\Sigma_{\boldsymbol{A}\boldsymbol{A}} + B^{[j]} \Sigma_{\boldsymbol{\eps}} (B^{[j]})^\top\right)^{-1} \boldsymbol{a}.
	\end{split}
\end{equation}
%We have $b_i^{[j]} = \nabla f(y_i^\ast)(m^{[j]}) \in \R^d$.
The covariance kernels are given by
\begin{equation}\label{eq:kSequenceLemma}
	\begin{split}
	k^{[0]}(y,y') &= k(y,y') - \boldsymbol{c}(y)^\top \Sigma_{\boldsymbol{A}\boldsymbol{A}}^{-1} \boldsymbol{c}(y')\\
	k^{[j+1]}(y,y') &= 
	k(y,y') - \boldsymbol{c}(y)^\top \left(\Sigma_{\boldsymbol{A}\boldsymbol{A}} + B^{[j]} \Sigma_{\boldsymbol{\eps}} (B^{[j]})^\top\right)^{-1} \boldsymbol{c}(y').
\end{split}
\end{equation}
\end{proposition}

\begin{proof}
%By linear independence of the observational functionals $f(y_1^\ast),\ldots,f(y_n^\ast)$ and positive semi-definiteness of $\Sigma_{\boldsymbol \eta}$, $\mathrm{Var}(\boldsymbol{A})=\Sigma_{\boldsymbol{A}\boldsymbol{A}}$  definite:
%Linear independence of $f(y_1^\ast),\ldots,f(y_n^\ast) \in U^\ast$ implies independence of their Riesz representations $\mathrm{Riesz}(f(y_i^\ast))$ ($1\le i\le n$). 
%We have that the matrix
%\[
%{(\Sigma_{\boldsymbol{A}\boldsymbol{A}})}_{ij} - (\Sigma_{\boldsymbol \eta})_{ij} %=f(y_i^\ast)_{[1]}f(y_j^\ast)_{[2]}(k(\cdot,\cdot))
%= \langle \mathrm{Riesz}(f(y_i^\ast)),\mathrm{Riesz}(f(y_j^\ast)) \rangle_{U},
%\]
%is positive definite by the properties of Gram matrices. Since $\Sigma_{\boldsymbol \eta}$ is positive semi-definite, $\Sigma_{\boldsymbol{A}\boldsymbol{A}}$ is positive definite.

The matrix $\mathrm{Var}(\boldsymbol{A}-B^{[j]}\boldsymbol{\eps}) = \Sigma_{\boldsymbol{A}\boldsymbol{A}} + B^{[j]} \Sigma_{\boldsymbol{\eps}} (B^{[j]})^\top$ is positive definite: by the positive semi-definiteness of $\Sigma_{\boldsymbol{\eps}}$
\begin{equation}\label{eq:SigmaAAamended}
\boldsymbol{x}^\top B^{[j]} \Sigma_{\boldsymbol{\eps}}(B^{[j]})^\top \boldsymbol{x} 
= ((B^{[j]})^\top \boldsymbol{x})^\top \Sigma_{\boldsymbol{\eps}}((B^{[j]})^\top \boldsymbol{x}) \ge 0 \quad \forall \boldsymbol{x} \in \R^n,
\end{equation}
such that $ B^{[j]} \Sigma_{\boldsymbol{\eps}} (B^{[j]})^\top$ is positive semi-definite and $\Sigma_{\boldsymbol{A}\boldsymbol{A}} + B^{[j]} \Sigma_{\boldsymbol{\eps}} (B^{[j]})^\top$ is positive definite by \cref{ass:assumptionGlobal}.
Therefore, the stated expressions are well-defined.

Using the independence of $\boldsymbol{A}$ and $\boldsymbol{\eps}$
\begin{equation}\label{eq:ComputeC}
	\begin{split}
\mathrm{Cov}(\tilde{Z}(y),\boldsymbol{A} - B^{[j]}\boldsymbol{\eps})
&= \mathrm{Cov}(\tilde{Z}(y),\boldsymbol{A})\\
& = \mathrm{Cov}(\tilde{Z}(y),(f(y_1^\ast)(\tilde Z), \ldots, f(y_n^\ast)(\tilde Z))^\top)\\
&= \begin{pmatrix}
	f(y_1^\ast)_{[1]}(k(\cdot, y)), & \ldots, & f(y_n^\ast)_{[1]}(k(\cdot, y))
\end{pmatrix}\\
&= \boldsymbol{c}(y)^\top.
	\end{split}
\end{equation}

With this and by the formula for conditional means \cite[Prop. 3.13]{Eaton2007} applied pointwise (notice that the definition of $A$ includes the observation values)
\begin{align}\nonumber
m^{[0]} & = m + \mathrm{Cov}(\tilde{Z},\boldsymbol{A}) \mathrm{Var}(\boldsymbol{A})^{-1} (0 -\mathbb{E}[\boldsymbol{A}])
= m - \boldsymbol{c}(\cdot)^\top \Sigma_{\boldsymbol{A}\boldsymbol{A}}^{-1} \boldsymbol{a}
 \\ \label{eq:recursionMean}
m^{[j+1]} &= m + \mathrm{Cov}(\tilde{Z},\boldsymbol{A}-B^{[j]}\boldsymbol{\eps})\mathrm{Var}(\boldsymbol{A}-B^{[j]}\boldsymbol{\eps})^{-1} (0- \mathbb{E}[\boldsymbol{A} - B^{[j]}\boldsymbol{\eps}])
\\ \nonumber
&= m - \boldsymbol{c}(\cdot)^\top \left(\Sigma_{\boldsymbol{A}\boldsymbol{A}} + B^{[j]} \Sigma_{\boldsymbol{\eps}} (B^{[j]})^\top\right)^{-1} \boldsymbol{a},
\end{align}
where we have used the independence of $\boldsymbol{A}$ and $\boldsymbol{\eps}$ and that $\boldsymbol{\eps}$ is centred. %Here $\boldsymbol{c}(\cdot) = (f(y_1^\ast)_{[1]}(k(\cdot ,\cdot)), \ldots, f(y_n^\ast)_{[1]}(k(\cdot ,\cdot)))^\top$ denotes the vector of applications of the linear functionals $f(y_i^\ast)_{[1]}$ to the first input of the kernel $k(\cdot ,\cdot)$.
%Notice that $\mathrm{Cov}(\tilde{Z},\boldsymbol{A}) = \boldsymbol{c}(\cdot)^\top$ is a row-vector-valued function of the GP index $y\in \R^d$ of the prior GP $\tilde Z$, with $i$-th component \[c_i(y)=\mathrm{Cov}(\tilde{Z}(y),A_i) = \mathrm{Cov}(\tilde{Z}(y),f(y_i^\ast)(\tilde Z)) = f(y_i^\ast)_{[1]}(k(\cdot,y)).\]

Applying the vector of linear functionals $\boldsymbol{f}' = (\nabla f(y_1^\ast)(\cdot), \ldots, \nabla f(y_n^\ast)(\cdot))^\top$ to both sides of \eqref{eq:recursionMean}, yields the following recursive formula in $\R^{nd}$ for the vector $\boldsymbol{b}^{[j]} = (b_1^{[j]}, \ldots, b_n^{[j]})^\top$:
\begin{equation}\label{eq:bSequence}
	\boldsymbol{b}^{[0]} = \boldsymbol{f}'(m) - \boldsymbol{K}' \Sigma_{\boldsymbol{A}\boldsymbol{A}}^{-1} \boldsymbol{a}, \quad 
	\boldsymbol{b}^{[j+1]} = \boldsymbol{f}'(m) - \boldsymbol{K}' \left(\Sigma_{\boldsymbol{A}\boldsymbol{A}} + B^{[j]} \Sigma_{\boldsymbol{\eps}} (B^{[j]})^\top\right)^{-1} \boldsymbol{a}.
\end{equation}
Here $\boldsymbol{K}' \in \R^{nd \times n}$ is a block matrix with elements $K'_{ik} = \nabla f(y_i^\ast)_{[1]} f(y_k^\ast)_{[2]}(k(\cdot,\cdot)) \in \R^{d\times 1}$ as introduced in \eqref{eq:DefKDash}.

By the formulas for conditional covariance \cite[Prop. 3.13]{Eaton2007} applied pointwise and \eqref{eq:ComputeC}, the covariance functions are given by
\begin{equation}\label{eq:kSequence}
	k^{[j+1]}(y,y') = 
	k(y,y') - \boldsymbol{c}(y)^\top \left(\Sigma_{\boldsymbol{A}\boldsymbol{A}} + B^{[j]} \Sigma_{\boldsymbol{\eps}} (B^{[j]})^\top\right)^{-1} \boldsymbol{c}(y').
\end{equation}

%Recall from \eqref{eq:SigmaAA} that the matrix $\Sigma_{\boldsymbol{A}\boldsymbol{A}} \in \R^{n \times n}$ has entries $(\Sigma_{\boldsymbol{A}\boldsymbol{A}})_{ik} = f(y_i^\ast)_{[1]} f(y_k^\ast)_{[2]}(k(\cdot,\cdot))$.
\end{proof}

\subsection{Proof of \cref{thm:MAIN} (Computation of $S$)}

The preparations in \cref{sec:PrepMainThmProof} let us restate \cref{thm:MAIN} in terms of the processes $Z^{[j]}$.

%in a slightly stronger form that we will prove.

\begin{theorem}\label{thm:ZjConvergence}
If the sequence of vectors $\boldsymbol{b}^{[j]}$ defined in \eqref{eq:bSequenceLemma} converges to a limit $\boldsymbol{b}^{[\infty]} = \begin{pmatrix}
	b_1^{[\infty]}, & \ldots & b_n^{[\infty]}
\end{pmatrix}^\top \in \R^{nd}$,
then the sequence of GPs $Z^{[j]}$ converges in finite-dimensional distributions to a limit process $Z^{[\infty]}$.
The limit process $Z^{[\infty]}$ fulfils the defining equation of $S$ \eqref{eq:defSRecall} and $Z^{[\infty]} \sim \mathcal{N}(m^{[\infty]},k^{[\infty]})$ with
\begin{equation}\label{eq:SDistribution}
	\begin{split}
m^{[\infty]}	&= m - \boldsymbol{c}(\cdot)^\top \left(\Sigma_{\boldsymbol{A}\boldsymbol{A}} + B^{[\infty]} \Sigma_{\boldsymbol{\eps}} (B^{[\infty]})^\top\right)^{-1} \boldsymbol{a}\\
k^{[\infty]}(y,y') &= 
k(y,y') - \boldsymbol{c}(y)^\top \left(\Sigma_{\boldsymbol{A}\boldsymbol{A}} + B^{[\infty]} \Sigma_{\boldsymbol{\eps}}(B^{[\infty]})^\top\right)^{-1} \boldsymbol{c}(y'),
	\end{split}
\end{equation}
where $B^{[\infty]} = B(\boldsymbol{b}^{[\infty]})\in \R^{n \times nd}$ is the block-diagonal matrix form of $\boldsymbol{b}^{[\infty]}$ as in \eqref{eq:BNotation}.
%\[B^{[\infty]}=\begin{pmatrix}
	%(b_1^{[\infty]})^\top & \\
	%& (b_2^{[\infty]})^\top & \\
	%&  & \ddots \\
	%&  & & (b_n^{[\infty]})^\top 
%\end{pmatrix}\in \R^{n \times nd}.\]
\end{theorem}

\begin{proof}
The matrix $\Sigma_{\boldsymbol{A}\boldsymbol{A}} + B^{[\infty]} \Sigma_{\boldsymbol{\eps}}( B^{[\infty]})^\top$ is positive definite, since $\Sigma_{\boldsymbol{A}\boldsymbol{A}}$ is positive definite by \cref{ass:assumptionGlobal} and $B^{[\infty]} \Sigma_{\boldsymbol{\eps}} ( B^{[\infty]})^\top$ is positive semi-definite (in analogy to the argument in \eqref{eq:SigmaAAamended}). Therefore, the expressions stated in \eqref{eq:SDistribution} are well-defined.

Assume convergence of $\boldsymbol{b}^{[j]}$ with limit $\boldsymbol{b}^{[\infty]}$. Then $m^{[j]}$ converges pointwise to $m^{[\infty]}$ and $k^{[j]}$ converges pointwise to $k^{[\infty]}$ as seen from the formulas of \cref{prop:UpdateFormulas}.

Since $m^{[\infty]}$ is the mean and $k^{[\infty]}$ is the kernel of the posterior GP $\tilde Z \mid \{ f(y_i^\ast)(\tilde Z) - \eps_i^\top b_i^{[\infty]} + \eta_i = z_i^\ast \}_{i=1}^n$, $m^{[\infty]} \in U$ for the RKHS $U$ to $k$ and $k^{[\infty]}$ is a valid kernel function. 
Moreover, the relation $\boldsymbol{b}^{[j]} = \boldsymbol{f}'(m^{[j]})$ holds in the limit $j \to \infty$: as by the structure of the recursion formula for $m^{[j]}$ \eqref{eq:recursionMean}, the sequence $m^{[j]} - m$ is contained in the finite-dimensional linear subspace
\begin{equation}\label{eq:SubspaceConvergenceM}
\mathrm{span}_{\R}(f(y_1^\ast)_{[1]}(k(\cdot ,\cdot)),\ldots,f(y_n^\ast)_{[1]}(k(\cdot ,\cdot))) \subset U.
\end{equation}
Since on this finite-dimensional subspace pointwise convergence and convergence in the RKHS norm are equivalent, we conclude that $m^{[j]} \to m^{[\infty]}$ in the RKHS norm. Therefore, since $\nabla f(y_i^{\ast})\in (U^\ast)^d$ are continuous linear functionals,
\[
b_i^{[\infty]} = \nabla f(y_i^{\ast})(m^{[\infty]})
= \nabla f(y_i^{\ast})(\mathbb{E}[Z^{[\infty]}]).
\]
Since the distribution of a GP is determined by its mean and covariance function, we have shown that $Z^{[j]}$ converges in finite-dimensional distributions to a limit process $Z^{[\infty]} \sim \mathcal{N}(m^{[\infty]},k^{[\infty]})$ that fulfils the defining equation for $S$ \eqref{eq:defSRecall}. 

%Assume that the sequence of GPs $Z^{[j]}$ converges in finite-dimensional distributions to a limit process $Z^{[\infty]}$. This implies pointwise convergence of $m^{[j]}$. Again, by the recursion formula for $m^{[j]}$ \eqref{eq:recursionMean}, the sequence $m^{[j]} - m$ converges pointwise in the finite-dimensional linear subspace \eqref{eq:SubspaceConvergenceM}, which implies convergence in RKHS norm. Thus, $b^{[j]}_i = \nabla f(y_i^\ast)(m^{[j]})$ converges for $j \to \infty$, since $\nabla f(y_i^\ast) \in (U^\ast)^d$.
\end{proof}

\subsection{Existence of $S$ and sufficient conditions for convergence of $\boldsymbol{b}^{[j]}$}\label{sec:bConvergence}

Utilising $\Sigma_{\boldsymbol{A}\boldsymbol{A}}$, $\boldsymbol{a}$ from \eqref{eq:aSigmaAADef}, let
\begin{equation}\label{eq:defg}
	g(\boldsymbol{b}) := \boldsymbol{f}'(m) - \boldsymbol{K}' \left(\underbrace{\Sigma_{\boldsymbol{A}\boldsymbol{A}} + B(\boldsymbol{b}) \Sigma_{\boldsymbol{\eps}} B(\boldsymbol{b})^\top}_{=:M(\boldsymbol{b})}\right)^{-1} \boldsymbol{a}
\end{equation}
such that the fixed point iteration \eqref{eq:bSequenceThm} of \cref{thm:MAIN} reads $\boldsymbol{b}^{[j+1]} = g(\boldsymbol{b}^{[j]})$.
Let $G' \in \R^{nd\times nd}$ denote the Gram matrix of the derivative functionals,
\[
G'_{(i,l),(k,r)} = \bigl\langle Df(y_i^\ast)[t_l],\, Df(y_k^\ast)[t_r]\bigr\rangle_{U^\ast},
\qquad 1\le i,k\le n,\ 1\le l,r\le d,
\]
where $t_l$ are an orthonormal basis of $\R^d$. 
(This is the prior covariance matrix of $\boldsymbol f'(\tilde Z)$.) Define
%Define
%\[
%\delta_A = \lambda_{\min}(\Sigma_{\boldsymbol A\boldsymbol A}) > 0,\qquad
%\kappa' = \|G'\|_2^{1/2},\qquad
%r = \|\Sigma_{\boldsymbol A\boldsymbol A}^{-1/2}\boldsymbol a\|_2,\qquad
\[
L = \frac{2\|G'\|_2^{1/2}\|\Sigma_{\boldsymbol A\boldsymbol A}^{-1/2}\boldsymbol a\|_2}{\lambda_{\min}(\Sigma_{\boldsymbol A\boldsymbol A})^{1/2}}  \|\Sigma_{\boldsymbol\eps}\|_2^{1/2}.
\]

The following \nameCref{prop:bConvergence} implies \cref{thm:SExists} and provides sufficient conditions on the convergence of the sequence $b^{[j]}$.

\begin{theorem}\label{prop:bConvergence}
	\;
	\begin{enumerate}
		\item The map $g$ of \eqref{eq:defg} leaves the set $\overline{\mathcal B} = \{\boldsymbol b \in \R^{nd} : \|\boldsymbol b - \boldsymbol f'(m)\|_2 \le \|G'\|_2^{1/2} \|\Sigma_{\boldsymbol A\boldsymbol A}^{-1/2}\boldsymbol a\|_2\}$ invariant and has a fixed point $\boldsymbol b^{[\infty]}\in \overline{\mathcal B}$. Hence, the GP $S$ as in \eqref{eq:defSRecall} exists (irrespective of convergence of the iteration \eqref{eq:bSequenceThm}).
		\item $L$ is a global Lipschitz bound for $g$ and the sequence $\boldsymbol b^{[j]} \to \boldsymbol b^{[\infty]}$ converges geometrically if $L<1$.
		\item If $L<1$ then $S$ with \eqref{eq:defSRecall} is unique.
	\end{enumerate}
\end{theorem}

\begin{proof}
	We consider the following estimates.
	
	\begin{enumerate}
		\item[(a)] Recall that
		\[
		M(b)=\Sigma_{AA}+B(b)\Sigma_{\varepsilon}B(b)^\top .
		\]
		Therefore $M(b)\succeq\Sigma_{AA}\succ0$ and $M(b)^{-1}\preceq\Sigma_{AA}^{-1}$, such that
		\begin{equation}\label{eq:Est1}
			\|M(b)^{-1}\|_2\leq\lambda_{\min}(\Sigma_{AA})^{-1}
			\quad\text{and}\quad
			\|M(b)^{-1/2}a\|_2\leq\|\Sigma_{AA}^{-1/2}a\|_2.
		\end{equation}
		
		\item[(b)] Let $C=B(b)\Sigma_{\varepsilon}^{1/2}$ and
		$X=C^\top \Sigma_{AA}^{-1}C\succeq0$. We have
		\begin{equation}\label{eq:EstPre2}
			\begin{split}
				(M(b)^{-1/2}C)^\top (M(b)^{-1/2}C)
				&=C^\top M(b)^{-1}C
				=C^\top (\Sigma_{AA}+CC^\top )^{-1}C\\
				&=C^\top (\Sigma_{AA}+CIC^\top )^{-1}C\\
				&\overset{(\ast)}{=}
				C^\top \bigl(\Sigma_{AA}^{-1}-\Sigma_{AA}^{-1}C
				(I+C^\top \Sigma_{AA}^{-1}C)^{-1}C^\top \Sigma_{AA}^{-1}\bigr)C\\
				&=X-X(I+X)^{-1}X
				\overset{(\ast\ast)}{=}I-(I+X)^{-1}\preceq I.
			\end{split}
		\end{equation}
		The identity $(\ast)$ follows by the matrix inversion lemma (Woodbury matrix identity). The identity $(\ast \ast)$ can be verified as follows:
		\begin{align*}
			X - X(I+X)^{-1}X 
			&= X \left( I - (I+X)^{-1}X \right) 
			= X \left( (I+X)^{-1}(I+X) - (I+X)^{-1}X \right) \\
			&= X(I+X)^{-1}\big((I+X)-X\big) 
			= X(I+X)^{-1} 
			= (I+X)^{-1}X \\
			&= (I+X)^{-1}\big((I+X)-I\big) 
			= I - (I+X)^{-1}
		\end{align*}
		
		Now \eqref{eq:EstPre2} implies that for all $b\in\mathbb R^{nd}$
		\begin{equation}\label{eq:Est2}
			\|M(b)^{-1/2}C\|_2\leq1.
		\end{equation}

		\item[(c)] Recall
		\[
		K'=\bigl(\nabla f(y_i^*)_{[1]}f(y_k^*)_{[2]}
		(k(\cdot,\cdot))\bigr)_{i,k}.
		\]
		We have, for all $b\in\mathbb R^{nd}$,
		\begin{align}\label{eq:Est3}
			&\left\|\bigl(\operatorname{Riesz}^{-1}f(y_k^*)\bigr)_k
			M(b)^{-1/2}\right\|_2^2\\
			&=\left\|M(b)^{-1/2}
			\underbrace{\bigl(\langle\operatorname{Riesz}^{-1}f(y_k^*),
				\operatorname{Riesz}^{-1}f(y_\ell^*)\rangle\bigr)_{k,\ell}}_{=\Sigma_{AA}-\Sigma_\eta\preceq M(b)}
			M(b)^{-1/2}\right\|_2
			\leq1.
		\end{align}
		With this,
		\begin{align}
			\|K'M(b)^{-1/2}\|_2
			%&=\left\|\bigl(\langle
			%\operatorname{Riesz}^{-1}Df(y_i^*)[e_j],
			%\operatorname{Riesz}^{-1}f(y_k^*)\rangle\bigr)_{i,k}
			%M(b)^{-1/2}\right\|_2\notag\\
			&\leq
			\left\|\bigl(\operatorname{Riesz}^{-1}Df(y_i^*)[t_j]\bigr)_{i,j}\right\|_2
			\left\|\bigl(\operatorname{Riesz}^{-1}f(y_k^*)\bigr)_k
			M(b)^{-1/2}\right\|_2\notag\\
			&\overset{\eqref{eq:Est3}}{\leq}\|G'\|_2^{1/2}\cdot1
			=\|G'\|_2^{1/2}.\label{eq:Est4}
		\end{align}
		
		\item[(d)] For all $b\in\mathbb R^{nd}$ we have
		\begin{align}
			\|g(b)-f'(m)\|_2
			&=\|-K'M(b)^{-1}a\|_2
			=\|K'M(b)^{-1/2}M(b)^{-1/2}a\|_2\notag\\
			&\leq\|K'M(b)^{-1/2}\|_2\,\|M(b)^{-1/2}a\|_2
			\overset{\eqref{eq:Est1}\eqref{eq:Est4}}{\leq}
			\|G'\|_2^{1/2}\,\|\Sigma_{AA}^{-1/2}a\|_2.\label{eq:Est5}
		\end{align}
	\end{enumerate}
	
	The estimate \eqref{eq:Est5} shows that $g$ leaves the compact ball
	\[
	\overline{\mathcal B}
	=\bigl\{b\in\mathbb R^{nd}:
	\|b-f'(m)\|_2
	\leq\|G'\|_2^{1/2}\|\Sigma_{AA}^{-1/2}a\|_2\bigr\}
	\]
	invariant. Since $M(b)\succ0$ for all $b\in\mathbb R^{nd}$,
	$g$ is continuous. By Brouwer's fixed point theorem, there exists
	a fixed point $b^{[\infty]}\in\overline{\mathcal B}$.
	In analogy to the proof of \cref{thm:ZjConvergence}, any fixed point $b^{[\infty]}$ defines a  GP $\tilde Z \mid \{ f(y_i^\ast)(\tilde Z) - \eps_i^\top b_i^{[\infty]} + \eta_i = z_i^\ast \}_{i=1}^n$ with mean $m^{[\infty]}$ and covariance kernel $k^{[\infty]}$ given by \eqref{eq:SDistribution} that fulfils the defining relation \eqref{eq:defSRecall} of $S$.
	
	For the second part of the statement, let us compute a Lipschitz constant for $g$. Let
	$b,v\in\mathbb R^{nd}$.
	Denoting the derivative of $M(\boldsymbol b)$ in the direction of a vector $\boldsymbol v \in \R^{nd}$ by $DM(\boldsymbol b)[\boldsymbol v]$ and using
	$D(M(\boldsymbol b)^{-1})[\boldsymbol v] 
	= -M^{-1}(\boldsymbol b)DM(\boldsymbol b)[\boldsymbol v]M^{-1}(\boldsymbol b)$, the Jacobian $Dg(\boldsymbol{b})$ in the direction of $\boldsymbol v \in \R^{nd}$ is given by
	\begin{equation}\label{eq:Dgb}
	\begin{split}
		Dg(\boldsymbol b)[v] &= -\boldsymbol K' D(M(\boldsymbol b)^{-1})[\boldsymbol v] a \\
		&= \boldsymbol K' M^{-1}(\boldsymbol b)DM(\boldsymbol b)[\boldsymbol v]M^{-1}(\boldsymbol b) a \\
		&= \boldsymbol K' M^{-1}(\boldsymbol b)
		(B(\boldsymbol v) \Sigma_{\boldsymbol{\eps}} B(\boldsymbol b)^\top
		+ B(\boldsymbol b) \Sigma_{\boldsymbol{\eps}} B(\boldsymbol v)^\top)
		M^{-1}(\boldsymbol b) \boldsymbol{a},
	\end{split}
\end{equation}
	where $B(\boldsymbol v)$ employs the block matrix construction \eqref{eq:BNotation}.
	Consider the split
	\begin{align*}
		Dg(b)[v]
		&=\underbrace{K'M(b)^{-1}B(v)\Sigma_{\varepsilon}
			B(b)^\top M(b)^{-1}a}_{=:T_1}\\
		&\quad+\underbrace{K'M(b)^{-1}B(b)\Sigma_{\varepsilon}
			B(v)^\top M(b)^{-1}a}_{=:T_2}.
	\end{align*}
	We have, using $C=B(b)\Sigma_{\varepsilon}^{1/2}$,
	\begin{align*}
		\|T_1\|_2
		&\leq
		\underbrace{\|K'M(b)^{-1/2}\|_2}_{\eqref{eq:Est4}}
		\underbrace{\|M(b)^{-1/2}\|_2}_{\eqref{eq:Est1}}
		\underbrace{\|B(v)\|_2}_{\leq\|v\|_2}
		\|\Sigma_{\varepsilon}^{1/2}\|_2
		\underbrace{\|C^\top M(b)^{-1/2}\|_2}_{\eqref{eq:Est2}}
		\underbrace{\|M(b)^{-1/2}a\|_2}_{\eqref{eq:Est1}}\\
		&\leq\|G'\|_2^{1/2}
		\lambda_{\min}(\Sigma_{AA})^{-1/2}
		\|v\|_2\,\|\Sigma_{\varepsilon}^{1/2}\|_2
		\cdot1\cdot\|\Sigma_{AA}^{-1/2}a\|_2.
	\end{align*}
	Analogously,
	\[
	\|T_2\|_2\leq
	\|G'\|_2^{1/2}\cdot1\cdot
	\|\Sigma_{\varepsilon}^{1/2}\|_2\,\|v\|_2\,
	\lambda_{\min}(\Sigma_{AA})^{-1/2}
	\|\Sigma_{AA}^{-1/2}a\|_2.
	\]
	Thus,
	\[
	\|Dg(b)[v]\|_2\leq
	\underbrace{\frac{2\|G'\|_2^{1/2}
			\|\Sigma_{\varepsilon}^{1/2}\|_2
			\|\Sigma_{AA}^{-1/2}a\|_2}
		{\sqrt{\lambda_{\min}(\Sigma_{AA})}}}_{=:L}
	\|v\|_2,
	\]
	and $\|Dg(b)\|_2\leq L$ for all $b\in\mathbb R^{nd}$.
	As $g$ is smooth, $L$ is a global Lipschitz constant.
	
	If $L<1$, then $g$ is a global contraction on $\mathbb R^{nd}$
	and, by Banach's fixed-point theorem, the fixed-point $b^{[\infty]}$
	is unique and $(b^{[j]})_{j\in\mathbb N}$ converges to
	$b^{[\infty]}$ geometrically.
	
	For the third part, notice that any stochastic process $S$ with \eqref{eq:defSRecall} is Gaussian and induces a fixed point $b^{[\infty]}$ of $g$ by construction of $g$. As the fixed point of $g$ is unique if $L<1$, the process $S$ is unique in distribution.
	
\end{proof}

\begin{remark}
An alternative to the Picard iterations $b^{[j+1]} = g(b^{[j]})$ is an application of Newton's method to $b \mapsto g(b) - b$. The expression for the Jacobian of $g$ is given in \eqref{eq:Dgb}.
\end{remark}

\section{Fundamental applications}\label{sec:Applications}

We illustrate basic applications of our methods and more elaborate experiments with popular models of physics-informed machine learning, and an application for a probabilistic pde solver. Source code, further details and diagnostics can be found on the linked GitHub repository (\url{https://github.com/Christian-Offen/noisy-physicsGP}).

\subsection{Basic examples}

\subsubsection{Noisy point observations at noisy input locations}\label{sec:Ex1}

\begin{figure}
	\begin{center}
	\includegraphics[width=0.9\textwidth]{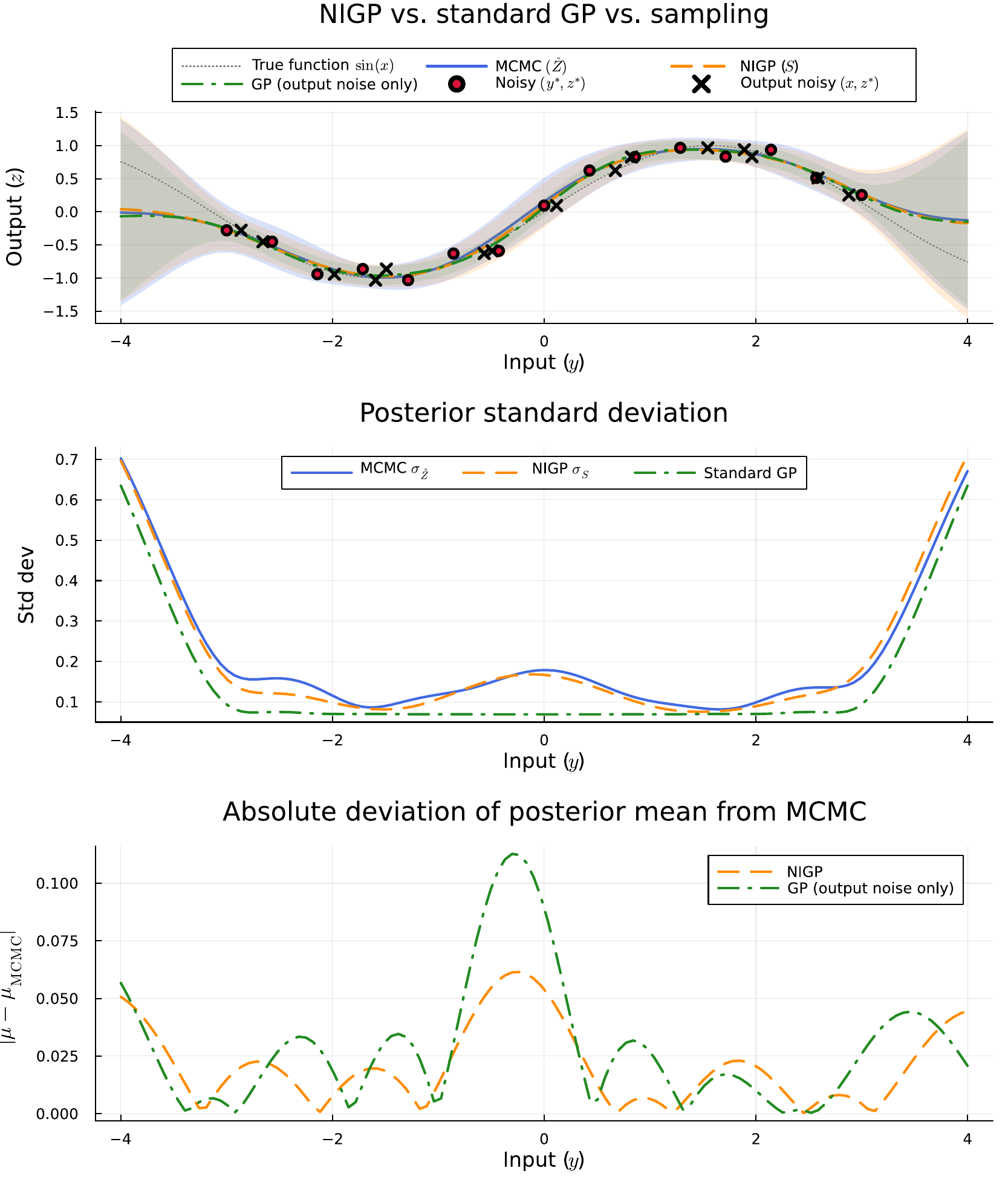}
	\end{center}
	\caption{Observation of noisy evaluations with corrupted input and output. Recovery of setting of McHutchon and Rasmussen \cite{McHutchonNIPS2011,McHutchonThesis}. The shaded areas in the top figure indicate the $2\sigma$ bands of the processes.}\label{fig:test1}
\end{figure}

\begin{table}
	\centering
	\begin{tabular}{lccccc}
		\toprule
		Method & \makecell{RMSE \\ mean--MC}  & $\max |\Delta\sigma|$ & $\overline{\KL}(\mathring{Z}|| \cdot)$ & RMSE vs $\sin$ & \makecell{$2\sigma$ \\ inclusion} \\
		\midrule
		$\mathring{Z}$ & $0$ & $0$ & $0$ & $2.316 \times 10^{-1}$ & $1.000$ \\
		NIGP $S$ & $2.658 \times 10^{-2}$ & $4.062 \times 10^{-2}$ & $3.057 \times 10^{-2}$ & $2.161 \times 10^{-1}$ & $1.000$ \\
		GP & $3.952 \times 10^{-2}$ & $1.093 \times 10^{-1}$ & $6.217 \times 10^{-1}$ & $2.291 \times 10^{-1}$ & $0.958$ \\
		\bottomrule
	\end{tabular}\caption{Experiment of \cref{fig:test1}, \cref{sec:Ex1}. Comparison on $y_{\text{test}} \in [-4, 4]$ (reference: MCMC $\mathring{Z}$; truth: $\sin$). Report of root-mean-square errors (RMSE), max.\ difference in standard deviation, mean KL divergence lower bound \eqref{eq:KLReportAv}, and the fraction of evaluation points $\sin(y_{\mathrm{test}})$ contained in the pointwise $2\sigma$ bands.}\label{tab:StatsTest1}
\end{table}

The Gaussian process $S$ is computed based on 15 observations $(y^\ast_i,z^\ast_i)$ with corrupted input and output. Here, the observables $f(y^\ast_i)$ are evaluation functionals and we recover the classical setting of McHutchon and Rasmussen \cite{McHutchonNIPS2011,McHutchonThesis}. For in- and output, we use uncorrelated Gaussian noise $\Sigma_{\eps} = \mathrm{diag}(\sigma_\eps^2,\ldots,\sigma_\eps^2)$, $\sigma_\eps=0.25$, $\Sigma_{\eta} = \mathrm{diag}(\sigma_\eta^2,\ldots,\sigma_\eta^2)$, $\sigma_\eta=0.1$.
The prior is a Gaussian process with zero mean and squared exponential kernel $k(x,x') = \sigma_f^2 \exp\left(-\frac 12 \left(\frac{(x-x')}{\ell} \right)^2\right)$ as covariance function with $\sigma_f=1=\ell$. No hyper-parameter fitting was performed.
Mean and covariance of the true posterior $\mathring Z$ are computed using Markov Chain Monte Carlo (MCMC) sampling. \Cref{fig:test1} compares the means and standard deviation of the NIGP $S$, the true posterior $\mathring Z$, and a standard GP, where the input noise is ignored. Indeed, the NIGP $S$ predicts the standard deviation of $\mathring Z$ much better than a standard GP. This is consistent with observations by McHutchon and Rasmussen \cite{McHutchonNIPS2011,McHutchonThesis}.

The better prediction is evidenced further by the statistical scores (root-mean-square errors (RMSE), max.\ difference in standard deviation, and the fraction of test points contained in the pointwise $2\sigma$ bands) that we report in \cref{tab:StatsTest1}. $\overline{\KL}(\mathring{Z}|| \cdot)$ in \cref{tab:StatsTest1} refers to the average of the following lower bounds for pointwise KL divergences of $S$ or the standard GP with $\mathring{Z}$, respectively: for any $y$, denote the law of $\mathring{Z}(y)$ by $P_{\mathring{Z}(y)}$ and the law of a moment matched Gaussian distribution by  $P_{\mathcal N\mathring{Z}(y)}$. Let $Q$ be a Gaussian process over the same index set. For any test point $y$ we have
\begin{equation}\label{eq:KLReport}
\KL(P_{\mathring{Z}(y)}||P_{Q(y)}) = \KL(P_{\mathring{Z}(y)}||P_{\mathcal N\mathring{Z}(y)}) + \KL(P_{\mathcal N\mathring{Z}(y)}||P_{Q(y)})
\end{equation}
with the KL divergence of GPs
\begin{equation}\label{eq:GaussianKL}
\KL(P_{\mathcal N\mathring{Z}(y)}||P_{Q(y)}) = \log\left(\frac {\sigma_{Q(y)}} {\sigma_{\mathring{Z}(y)}} \right) +\frac 12 \left(\frac{\sigma_{\mathring{Z}(y)}^2 + (\mu_{\mathring{Z}(y)} - \mu_{Q(y)})^2} {\sigma_{Q(y)}^2}  - 1\right).
\end{equation}

Averaging \eqref{eq:KLReport} over test points $y_1,\ldots,y_{N_{\mathrm{test}}}$, we have
\begin{equation}\label{eq:KLReportAv}
	\frac 1 N_{\mathrm{test}} \sum_i \KL(P_{\mathring{Z}(y_i)}||P_{Q(y_i)}) 
	=\frac 1 N_{\mathrm{test}} \sum_i \KL(P_{\mathring{Z}(y_i)}||P_{\mathcal N\mathring{Z}(y_i)}) 
	+ \underbrace{\frac 1 N_{\mathrm{test}}  \sum_i \KL(P_{\mathcal N\mathring{Z}(y_i)}||P_{Q(y_i)})}_{=: \overline{\KL}(\mathring{Z}||Q)}.
\end{equation}

The experiments report $\overline{\KL}$, which is easily computable using \eqref{eq:GaussianKL}. Also notice that the first summand in \eqref{eq:KLReportAv} depends on $\mathring Z$ only, such that $\overline{\KL}$ is a meaningful quantity for comparing $S$ and other GPs.
Moreover, we report the fraction of test points with $|\sin(y)-\mu(y)| \le  2\sigma(y)$.

\subsubsection{Noisy derivative observations at noisy input locations}\label{sec:ExNoisyDerivatives}

\begin{figure}
	\includegraphics[width=0.9\textwidth]{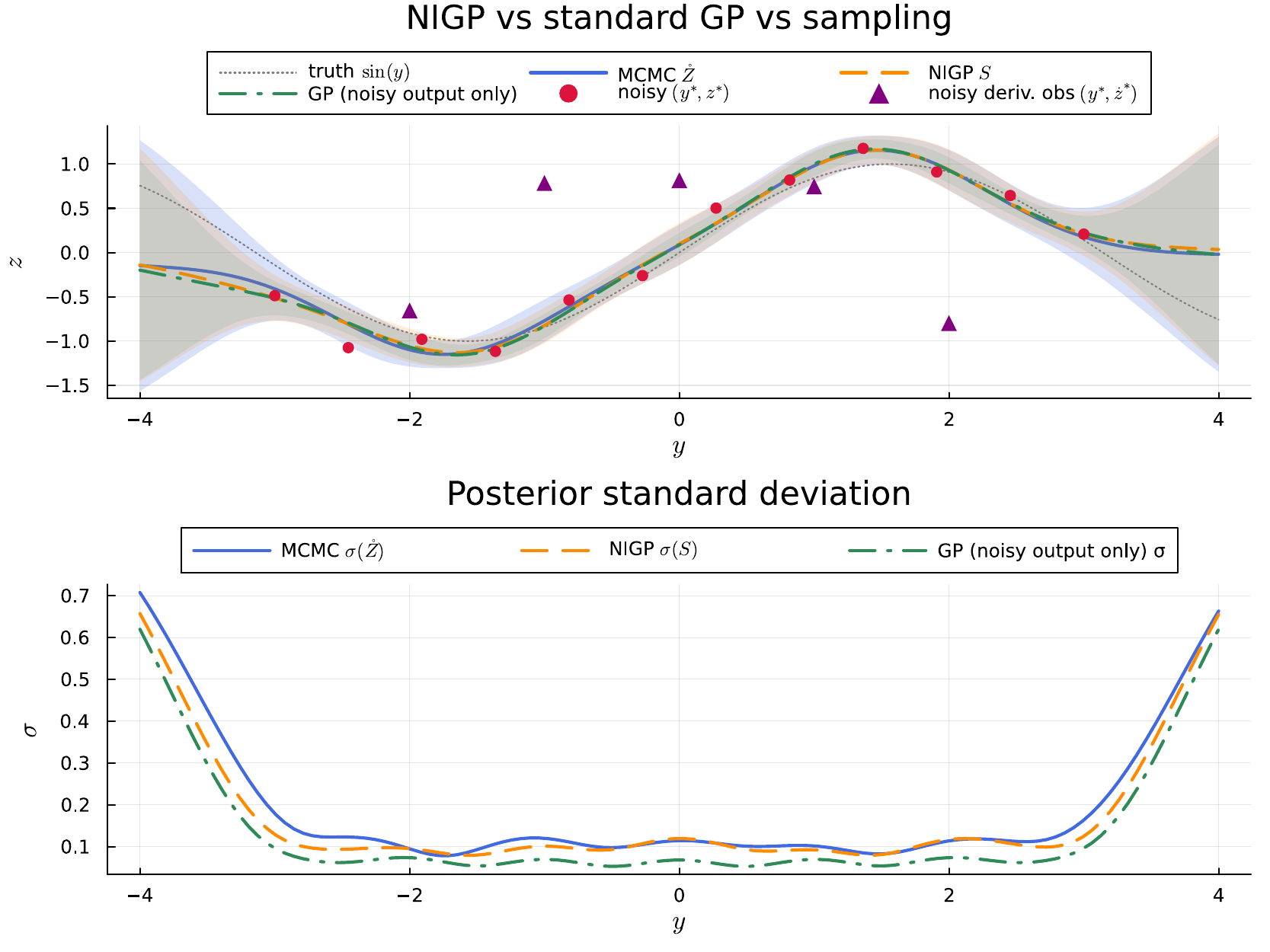}
	\caption{Observation of noisy evaluations and derivatives with corrupted input and output (\cref{sec:ExNoisyDerivatives}). The new NIGP $S$ predicts the standard deviation better than a traditional GP that ignores input noise.}\label{fig:test2}
\end{figure}

\begin{table}
	\centering
	\begin{tabular}{lccccc}
		\toprule
		Method & \makecell{RMSE \\ mean--MC}  & $\max |\Delta\sigma|$ & $\overline{\KL}(\mathring{Z}|| \cdot)$ & RMSE vs $\sin$ & \makecell{$2\sigma$ \\ inclusion rate} \\
		\midrule
		$\mathring{Z}$ & $0$ & $0$ & $0$ & $2.936 \times 10^{-1}$ & $0.950$ \\
		NIGP $S$      & $4.399 \times 10^{-2}$ & $8.258 \times 10^{-2}$ & $7.377 \times 10^{-2}$ & $3.197 \times 10^{-1}$ & $0.867$ \\
		GP & $5.237 \times 10^{-2}$ & $1.301 \times 10^{-1}$ & $4.614 \times 10^{-1}$ & $3.283 \times 10^{-1}$ & $0.575$ \\
		\bottomrule
	\end{tabular}\caption{Experiment of \cref{fig:test2}, \cref{sec:ExNoisyDerivatives}. Comparison on $y_{\text{test}} \in [-4, 4]$ (reference: MCMC $\mathring{Z}$; truth: $\sin$). Report of root-mean-square errors (RMSE), max.\ difference in standard deviation, Gaussian moment-matching KL lower bound \eqref{eq:KLReportAv}, and the fraction of evaluation points $\sin(y_{\mathrm{test}})$ contained in the pointwise $2\sigma$ bands.}\label{tab:StatsTest2}
\end{table}

\Cref{fig:test2} shows an experiment, where in addition to evaluations of a process also derivatives are observed. Again, in- and output locations are corrupted by i.i.d.~Gaussian noise with  $\sigma_\eps=0.2=\sigma_{\eps'}$ and $\sigma_\eta=0.1=\sigma_{\eta'}$ similar as before but with $\sigma_{\eps'}$ and $\sigma_{\eta'}$ denoting the standard deviation of the noise of the derivative observations. The same prior as in the previous experiment is used. Again, the mean and standard deviation of the Gaussian process $S$ and of the true posterior $\mathring Z$ show similar behaviour. Moreover, NIGP $S$ predicts the standard deviation significantly better than a traditional GP that ignores input noise. This is also evidenced by the statistical scores reported in \cref{tab:StatsTest2}.

\subsection{Physics-informed machine learning}

\subsubsection{Noisy observations of a Hamiltonian vector field}\label{sec:ExHam}

Conservative mechanical systems, among others, can be modelled as Hamiltonian systems, i.e.\
\begin{equation}\label{eq:HamEQ}
\frac{\d}{\d t} y(t) = J^{-1} \nabla H(y(t)), \quad J = \begin{pmatrix}
	0&-1_{d'}\\1_{d'} & 0
\end{pmatrix},
\end{equation}
where $y(t) \in \R^{d} = \R^{2d'}$, $d' \in \N$, $1_{d'}$ is the identity matrix, and the first $d'$ components correspond to position and the last $d'$ components to momenta of particles, for instance. Inference of a Hamiltonian function $H$ based on observations of trajectories $y(t)$ is a popular topic in scientific machine learning  \cite{Bertalan2019,EIDNES2024112738,hu2025Ham,hu2026learninghamiltonianstrajectorydata,David2023,SymHNN,HNN,symplecticShadowIntegrators,Dierkes2021,mason2023learninginterpretabledynamicsimages}.
The task can be approached by the article's method: consider noisy observations $(y_i^\ast,z^\ast_i) = (y_i^\ast,\dot y^\ast_i)$ of the Hamiltonian vector field. Here the observation functional is $f(y)(\tilde Z) = J^{-1} \nabla \tilde Z(y)$. Now the posterior $\mathring Z$ and the posterior GP $S$ are models for $H$. 

\begin{figure}
	\includegraphics[width=\textwidth]{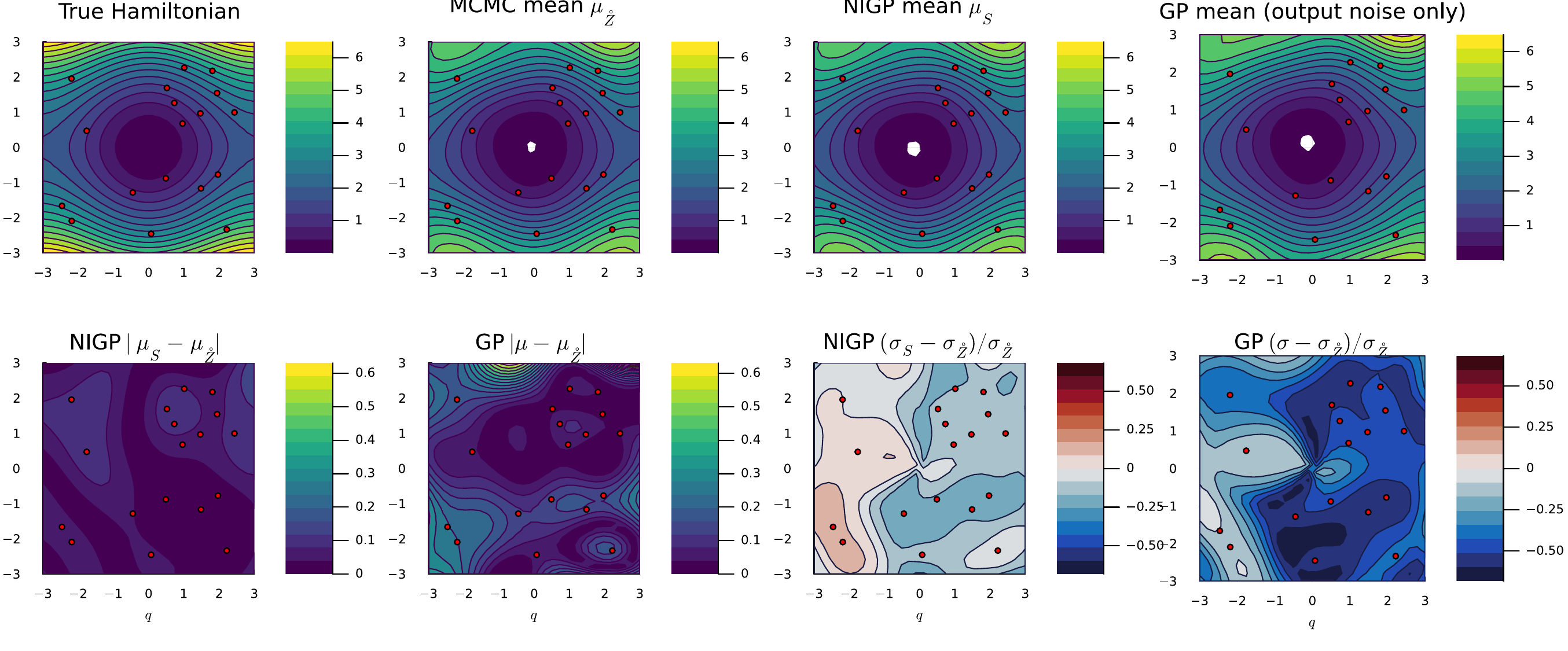}
	\caption{Hamiltonian vector field identification from corrupted positions and values.}\label{fig:test3}
\end{figure}

\begin{table}
	\centering
	\begin{tabular}{lccccc}
		\toprule
		Method & \makecell{RMSE \\ mean--MC}  & $\max |\Delta\sigma|$ & $\overline{\KL}(\mathring{Z}|| \cdot)$ & RMSE vs $H_{\mathrm{true}}$ & \makecell{$2\sigma$ \\ inclusion rate} \\
		\midrule
		 $\mathring{Z}$ & $0$ & $0$ & $0$ & $3.160 \times 10^{-1}$ & $0.989$ \\
		NIGP $S$ & $5.901 \times 10^{-2}$ & $1.167 \times 10^{-1}$ & $4.384 \times 10^{-2}$ & $3.206 \times 10^{-1}$ & $0.978$ \\
		GP & $1.591 \times 10^{-1}$ & $2.545 \times 10^{-1}$ & $8.849 \times 10^{-1}$ & $2.516 \times 10^{-1}$ & $0.952$ \\
		\bottomrule
	\end{tabular}\caption{Experiment of \cref{fig:test3}, \cref{sec:ExHam}. MC = MCMC mean of $\mathring Z$; $\overline{\KL}(\mathring{Z} \| \cdot)$ = mean Gaussian moment-matching KL lower bound \eqref{eq:KLReportAv} over the grid; inclusion rate = fraction of the $30\times 30 = 900$ grid points with $|H(q,p) -\mu(q,p)| \le 2\sigma (q,p)$; grid $(q,p) \in [-3.0, 3.0] \times [-3.0, 3.0]$}\label{tab:StatsTest3}
\end{table}

\Cref{fig:test3} shows an experiment in which the Hamiltonian of a mathematical pendulum is learned from 18 noisy vector field observations at the noisy input locations denoted by red dots with i.i.d.\ input noise $\sigma_\eps=0.15$ and output noise $\sigma_\eta=0.05$. The experiments confirm that mean and standard deviation of $\mathring{Z}$ are qualitatively approximated by $S$. Here, the prior uses the length scale $\ell=1.5$ and the scaling of $\sigma_f=2$. The plot indicates a better approximation of the standard deviation of $\mathring Z$ by the NIGP $S$ over a GP that ignores input noise.
%The number of samples in the MCMC approximation is 80000. The figures are not visually different from approximations with 50000 samples, indicating that convergence has been achieved.
Statistical scores comparing $\mathring Z$, $S$, and a GP that ignores the input noise are reported in \cref{tab:StatsTest3}. In this example the mean of $\mathring{Z}$ approximates $H_{\mathrm{true}}$ worse than the GP that ignores input noise in the root mean square sense. Since $S$ is designed as an approximation to $\mathring{Z}$, $S$ follows this behaviour. However, for the prediction of uncertainty, $S$ approximates the posterior covariance of $\mathring Z$ significantly better than a GP that ignores the input noise.

\subsubsection{Noisy observations of trajectories of a Lagrangian dynamics}\label{sec:ELExperiment}

Dual to Hamiltonian systems \eqref{eq:HamEQ}, Lagrangian systems can model conservative dynamical systems via Euler--Lagrange equations
\begin{equation}\label{eq:EL}
	\mathrm{EL}(L)(q,\dot q,\ddot q) = \dot q^\top \frac{\p^2 L}{\p \dot q \p q}(q,\dot q)
	+ \ddot q^\top \frac{\p^2 L}{\p \dot q \p \dot q}(q,\dot q)
	-\frac{\p L}{\p q}(q,\dot q) = 0
\end{equation}
for a scalar valued Lagrangian function $L(q,\dot q)$.
It is a popular problem in the scientific machine learning community to infer a Lagrangian $L$ based on dynamical observations $(q_i,\dot q_i, \ddot q_i)$ \cite{LNN,SymLNN,Off2025,LagrangianShadowIntegrators,allenblanchette2020lagnetvip,DLNNDensity,DLNNPDE,Qin2020}. 
However, noise in observations of $q$, $\dot q$, $\ddot q$ has not been considered yet in the context of GP models of $L$.

The method of this article (physics-informed NIGP) is applied as follows:
the Lagrangian $L$ is modelled as a GP prior over the index set $(q,\dot q)$. Consider the observation functionals
\begin{equation}\label{eq:ELObsFun}
	f(y)(L) = \mathrm{EL}(y)(L)
\end{equation}
the noisy input locations $y_i^\ast = (q_i,\dot q_i, \ddot q_i)$, and noise-free outputs $z_i^\ast=0$. This is a slight generalisation of the presented method as the Lagrangian does not depend on the full variable $y$ but only the first two components. This does not present any difficulties.

As proved in \cite{Off2025}, we may add additional conditions enforcing non-degeneracy without losing generality of the ansatz. This is related to the fact that Lagrangians are not uniquely determined by motion data but are ambiguous (gauge freedom). We can fix the value $z^\ast_a$ of $L$ at a point $y^\ast_a = (q_a,\dot q_a)$, the conjugate momentum $z^\ast_b$ at a point $y^\ast_b =(q_b,\dot q_b)$, and the scaling $z^\ast_c\not =0$ of the theory at a point $y^\ast_c =(q_c,\dot q_c, \ddot q_c)$, where $(q_c,\dot q_c, \ddot q_c)$ may not be a motion. 
This means we need to add the functionals\footnote{To be precise, $f_{c}$ may only evaluate one component of the Euler--Lagrange operator. This is irrelevant in the low-dimensional example.}
\begin{equation}\label{eq:Normalisation}
	f_{a}(L) = L(q_a,\dot q_a), \quad
	f_{b}(L) = \frac{\p L}{\p \dot q}(q_b,\dot q_b),
	\quad
	f_{c}(L) =  \mathrm{EL}((q_c,\dot q_c,\ddot{q}_c))(L),
\end{equation}
with the noise-free inputs $y^\ast_a$, $y^\ast_b$, $y^\ast_c$ and outputs $z^\ast_a$, $z^\ast_b$, $z^\ast_c$, respectively.

\begin{figure}
	\includegraphics[width=\textwidth]{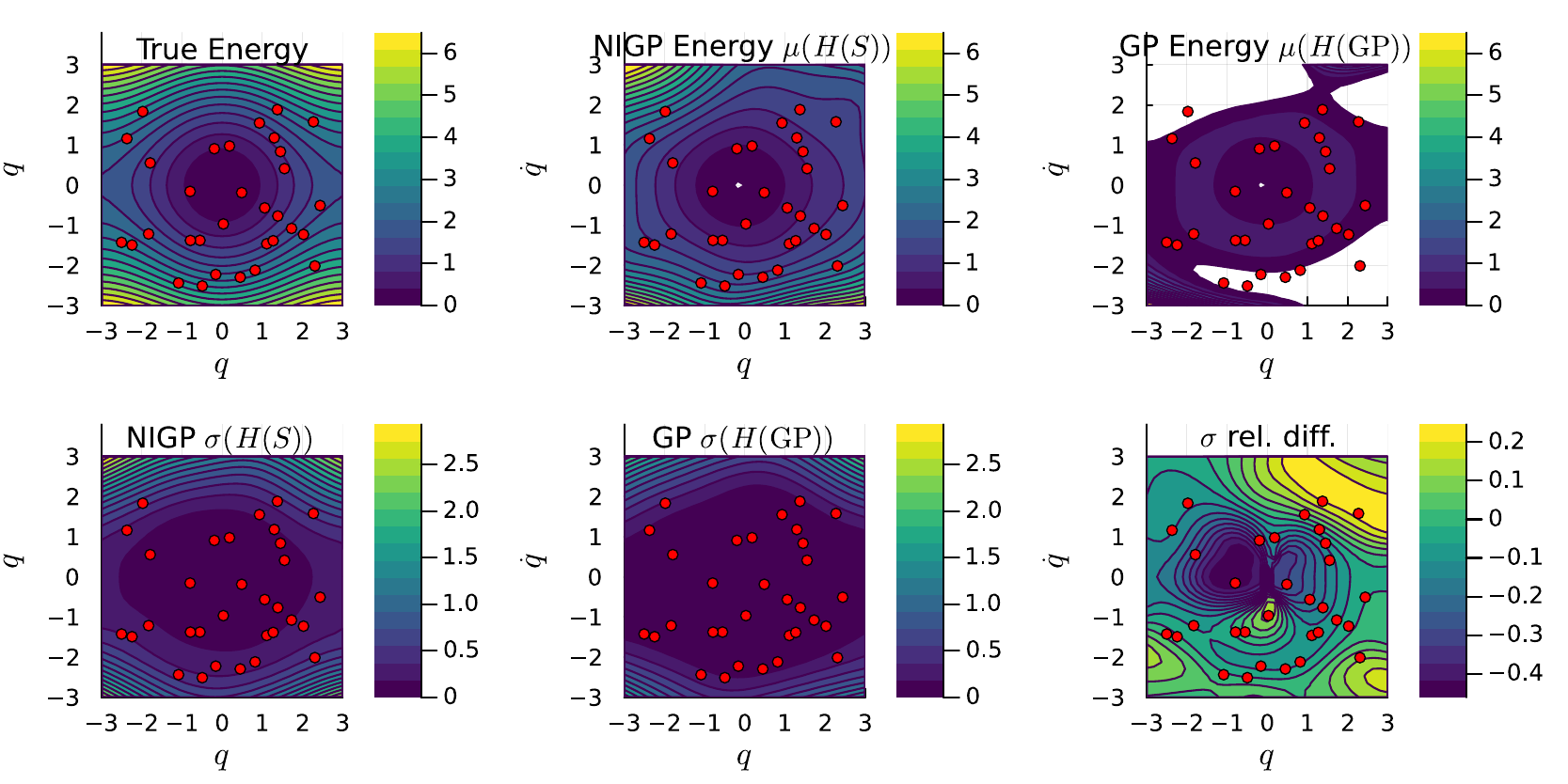}
	\caption{Euler--Lagrange dynamics learned from noisy position, velocity, and acceleration observations (\cref{sec:ELExperiment}). Red dots denote the noisy location of observations. Hamiltonian energies are derived from posteriors $S$, a GP ignoring input noise, and $\mathring Z$ of the Lagrangian and mean and standard deviations are compared. ``$\sigma$ rel.\ diff.''\ compares the relative error of $\sigma(H(S))$, where $\sigma(H(\mathring{Z}))$ is considered as reference.}\label{fig:test4}
\end{figure}

\begin{table}
	\centering
	\begin{tabular}{lcccc}
		\toprule
		Method & \makecell{RMSE \\ mean--MC} & $\max |\Delta\sigma|$ & $\overline{\KL}(H(\mathring{Z})|| \cdot)$ & \makecell{$2\sigma$ inclusion rate \\ of $\mu_{H(\mathring{Z})}$} \\
		\midrule
		$\mathring{Z}$ & $0$ & $0$ & $0$ & $1.000$ \\
		NIGP $S$ & $8.202 \times 10^{-1}$ & $3.134 \times 10^{-1}$ & $2.166 \times 10^{0}$ & $0.478$ \\
		GP & $2.439 \times 10^{0}$ & $9.336 \times 10^{-1}$ & $3.811 \times 10^{1}$ & $0.182$ \\
		\bottomrule
	\end{tabular}\caption{Experiment of \cref{fig:test4}, \cref{sec:ELExperiment}. The energies $H(q,\dot q)(L)$ derived from the learned Lagrangians are compared on a $35\times 35$ grid on $[-3,3]\times[-3,3]$ (reference: MCMC $\mathring{Z}$, 1e7 samples). RMSE of means, max.\ difference in standard deviation, mean of the Gaussian moment-matching KL lower bound \eqref{eq:KLReportAv}, and fraction of grid points with $|\mu_{H(\mathring{Z})}-\mu| \le 2\sigma$. (No canonical true Lagrangian exists due to non-identifiability, hence no RMSE against a ground truth is reported and $\mathring Z$ is considered as a reference.)}\label{tab:StatsTest4}
\end{table}

\Cref{fig:test4} and \cref{tab:StatsTest4} show an experiment with noisy data from mathematical pendulum dynamics governed by a Lagrangian $L_{\mathrm{true}}(q,\dot q) = \frac{1}{2}\dot q^2 + \cos(q)$. The data was simulated with uncorrelated noise $\Sigma_{\boldsymbol\epsilon} = \mathrm{diag}(\sigma^2,\ldots,\sigma^2)$ with $\sigma=0.1$ added. The harmonic oscillator Lagrangian $L(q,\dot q) = \frac{1}{2}(\dot q^2 - q^2)$ was used as prior. For normalisation via \eqref{eq:Normalisation}, we use $y^\ast_a=y^\ast_b=(0,0)$, $y^\ast_c=(0,0,1)$, $z^\ast_a=0$. $z^\ast_b=z^\ast_c=1$.

As Lagrangians are not uniquely determined even after normalisation with \eqref{eq:Normalisation} (non-identifiability), comparison of the mean posterior with $L_{\mathrm{true}}$ does not make sense. However, \eqref{eq:Normalisation} guarantees (under non-degeneracy assumptions) uniqueness of the energy $H(q,\dot q)(L) = \dot q \frac{\p L}{\p \dot q} - L(q,\dot q)$ \cite{Off2025}. Since $H(q,\dot q)(L)$ is a linear functional applied to $L$, we obtain a posterior GP $H(q,\dot q)(S)$, where $S$ (as in \eqref{eq:SDef}) is the posterior obtained by the article's physics-informed NIGP method. For comparison, we consider the posterior process $H(q,\dot q)(\mathring Z)$, whose mean and covariance are computed via MCMC sampling and a GP that ignores input noise information. \Cref{fig:test4} and \cref{tab:StatsTest4} show that the noise-free GP has trouble predicting the correct energy. 

Computationally, we observe that while the posterior $H(q,\dot q)(S)$ could be computed without issues on a standard laptop (Dell Latitude 5350), moment computation of $H(q,\dot q)(\mathring Z)$ required 1e6 to 1e7 samples before starting to converge and multi-threading execution strategies, which we performed on the HPC cluster BEAR.

\subsection{Probabilistic methods for PDEs}

\subsubsection{Heat distribution}\label{subsec:HeatExperiment}

\begin{figure}
	\includegraphics[width=\textwidth]{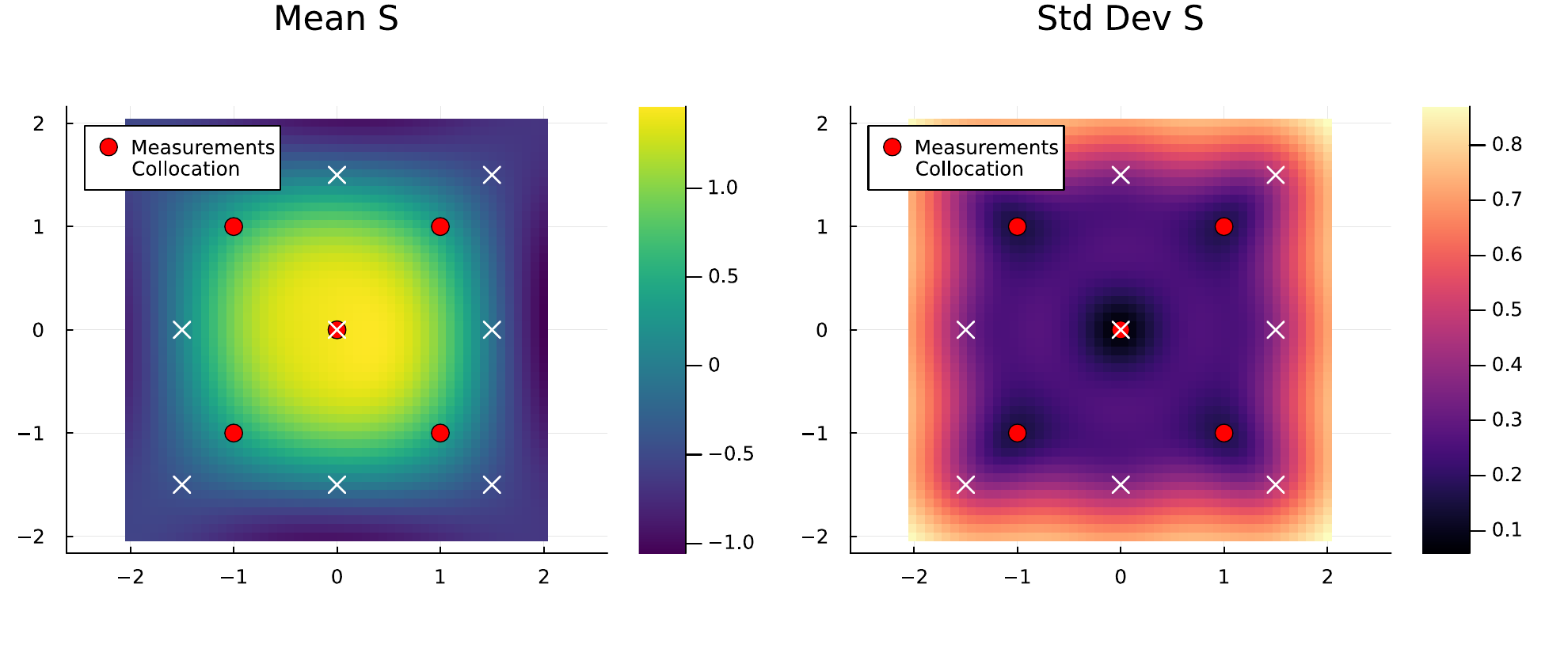}
	\includegraphics[width=\textwidth]{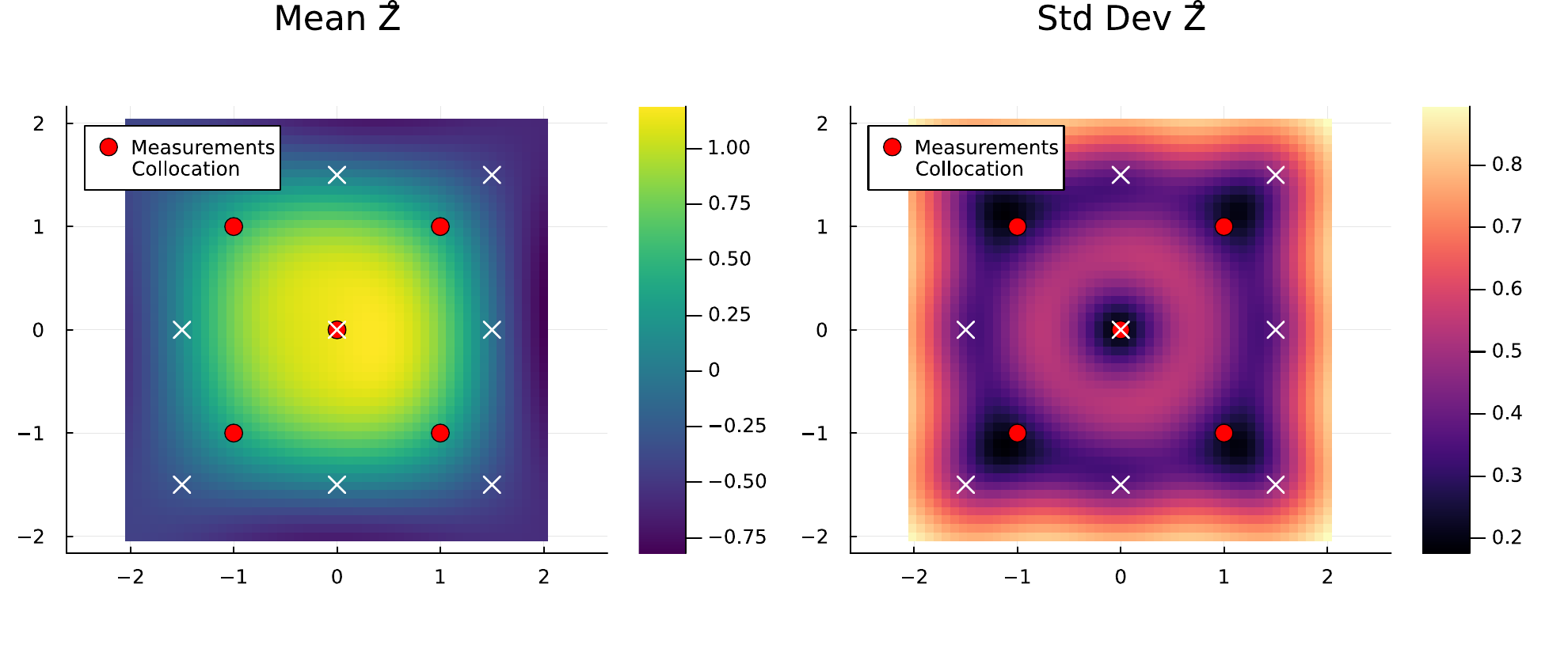}
	\includegraphics[width=\textwidth]{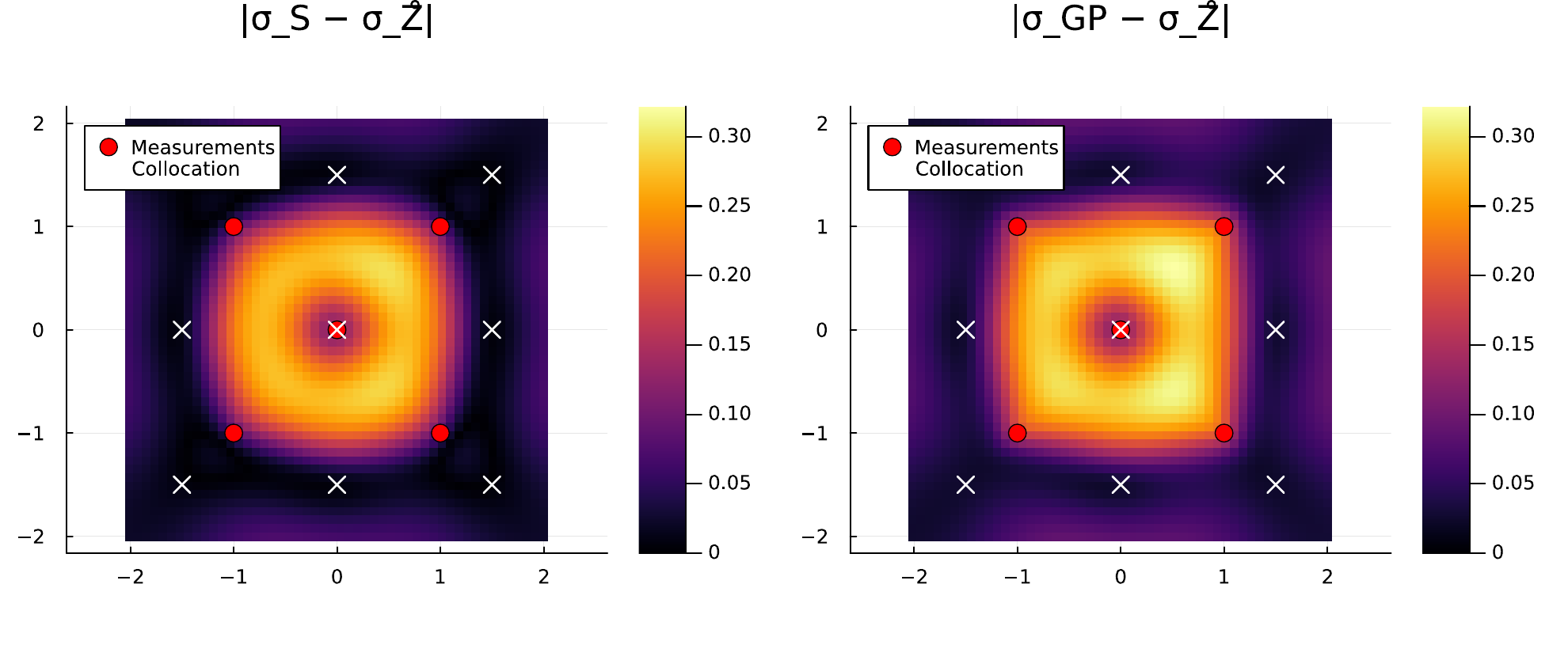}
	\caption{Heat distribution based on measurements with noise in location and values, informed by the heat equation at collocation points (\cref{subsec:HeatExperiment}). We show predictions of mean and standard deviation by our method $S$, the sampling-based $\mathring Z$, and a plot showing that the GP $S$ recovers the sampling based standard-deviation better than a GP that ignores input noise information.}\label{fig:test8}
\end{figure}

\begin{table}
	\centering
	\begin{tabular}{lcccc}
		\toprule
		Method & \makecell{RMSE \\ mean--MC} & $\max |\Delta\sigma|$ & $\overline{\KL}(\mathring{Z}|| \cdot)$ & \makecell{$2\sigma$ inclusion rate \\ of $\mu_{\mathring{Z}}$} \\
		\midrule
		$\mathring{Z}$ & $0$ & $0$ & $0$ & $1.000$ \\
		NIGP $S$ & $1.619 \times 10^{-1}$ & $2.961 \times 10^{-1}$ & $4.426 \times 10^{-1}$ & $0.987$ \\
		GP & $3.620 \times 10^{-1}$ & $3.218 \times 10^{-1}$ & $9.466 \times 10^{-1}$ & $0.973$ \\
		\bottomrule
	\end{tabular}\caption{Experiment of \cref{fig:test8}, \cref{subsec:HeatExperiment} (heat equation, $50\times 50$ grid on $[-2.0, 2.0]^2$; reference: MCMC $\mathring{Z}$). RMSE of means, max.\ difference in standard deviation, mean of the Gaussian moment-matching KL lower bound \eqref{eq:KLReportAv}, and fraction of test points with $|\mu_{\mathring{Z}}-\mu|\le 2\sigma$. (No canonical true heat distribution for comparison exists.) }\label{tab:StatsTest8}
\end{table}

Consider a metal plate modelled on a square domain $[-2,2]\times[-2,2]$ with conductivity $\kappa(y) = 1 + 0.1 y^1$.
We combine the heat equation and noisy measurements at noisy input locations to estimate the temperature distribution.

Consider five locations $\boldsymbol{y}^\ast_{\mathrm{measurement}} = ((-1,-1),(1,1),(-1,1),(1,-1),(0,0))$ with point measurements $\boldsymbol{z}^\ast_{\mathrm{measure}} = (0.2, 0.1, 0.3, 0.2, 1.5)$. Both, the locations (standard deviation $\sigma_{\eps,\mathrm{measurement}}=0.1$ each component) and measurements (standard deviation $\sigma_{\eta,\mathrm{measurement}}=0.05$) are noisy with uncorrelated noise.
Additionally, consider (noise-free) collocation points $y^\ast_{\mathrm{coll}}$ on a $3 \times 3$ mesh.
% = ((-1.5, -1.5), ( -1.5, 0.0), ( -1.5, 1.5), ( 0.0, -1.5), ( 0.0, 0.0), ( 0.0, 1.5), ( 1.5, -1.5), ( 1.5, 0.0), ( 1.5, 1.5) ((-1.5,-1.5),(-1.5,0))$.
To inform a GP prior $\tilde Z \sim \mathcal N(m,k)$ with $k(x,x') = \sigma_f^2 \exp\left(-\frac 12 \left(\frac{\|x-x'\|}{\ell} \right)^2\right)$, $\sigma_f = \ell=1$, $m \equiv 0$, we use evaluation functionals for the point measurements and the functional
\[
f_{\mathrm{coll}}(y)(\tilde Z) = \kappa(y) \Delta \tilde Z(y) + \nabla \kappa(y) \cdot \nabla \tilde Z(y)
\]
with noise-free outputs $\boldsymbol {z}^\ast_{\mathrm{coll}} = 0$ for imposing the heat equation at the collocation points. 
The mean and standard deviation of the posterior distribution $S$ computed via \cref{thm:MAIN} is displayed in \cref{fig:test8}. Additionally, we plot mean and standard deviation of the posterior $\mathring Z$, which we approximated using MCMC sampling (No-U-Turn Sampler).
We see that $S$ slightly underestimates the standard deviation in an annulus around the centre, while the general patterns and overall magnitude in the standard deviations of $\mathring Z$ and $S$ are similar and yield a better prediction than when an input-noise-free GP is used.

%It shows slightly improved behaviour over a physics-informed GP regression model \cite{pfoertner2024physicsinformedgaussianprocessregression} that ignores input noise and has the same online cost. 

%This experiment is a typical example in physics-informed GP regression \cite{pfoertner2024physicsinformedgaussianprocessregression}, but uncertainty in the measurement location has not been considered here.

If the location of the measurements are deterministic (noise-free), our method in this example recovers a technique called {\em physics-informed GP regression} in the literature \cite{pfoertner2024physicsinformedgaussianprocessregression}. Our method enables modelling of noisy location data of the measurements. In this example, this leads to a better prediction of model uncertainty at the same online cost as input-noise-free physics-informed GP regression as seen in the \cref{fig:test8} and further evidenced in \cref{tab:StatsTest8}.

\section{Summary and Outlook}

We have introduced an extension to noisy input Gaussian processes (NIGP) to arbitrary general linear observations and generally correlated input noise.
This enables us to apply GPs in applications of physics-informed machine learning and probabilistic PDE solvers. 
Extended NIGP computes a series of GPs that approximates the intractable posterior distribution of a non-Gaussian stochastic process $\mathring Z$, which represents a GP prior conditioned on linear observations at noisy input locations. We prove existence of $\mathring Z$, and prove a convergence result of the extended NIGP series against a GP $S$, and compare moments of $\mathring Z$ and $S$ in various examples. Further analysis is performed, providing additional insights into the modelling approximation. 

Computing $S$ instead of $\mathring Z$ has a clear computational advantage: moment computations of $\mathring Z$ require sampling or numerical integration, while $S$ is a GP which can be evaluated with the typical computational costs of GP evaluations, after an iterative sequence limit has been computed offline.
We show several fundamental examples, including examples of physics-informed machine learning (Hamiltonian learning, Lagrangian learning) and of probabilistic methods for solving PDEs to balance noisy measurements and a physics model described by a PDE.

Further optimisation of computational aspects, using similar ideas as those that followed McHutchon and Rasmussen's publications on NIGP, appear applicable as indicated in \cref{sec:ComputationalRemarks}. This, alongside a more application focused exploration, is left to future research.

\section*{Acknowledgements}

The computations described in this paper were performed using the University of Birmingham's BlueBEAR HPC service, which provides a High Performance Computing service to the University's research community. See \href{http://www.birmingham.ac.uk/bear}{http://www.birmingham.ac.uk/bear} for more details.
The author acknowledges the use of large language models to explore proof strategies and assist in writing code for the numerical experiments. All mathematical results, implementations, and numerical findings were independently verified by the author, who assumes full responsibility for all content.

\appendix\label{appendix}

\section{Abstract Wiener space setting}\label{app:WienerSpaceSetting}

In this article, we apply functionals (elements in the dual of a RKHS) to Gaussian processes.
As by the Kallianpur 0-1 law \cite{Kallianpur1970}, realisations of Gaussian processes almost surely do not lie in their associated RKHS, if the RKHS is infinite-dimensional.
The interpretation of applying functionals to Gaussian processes has been made rigorous by Kanagawa, Hennig, Sejdinovic, Sriperumbudur in the context of physics-informed Gaussian process regression \cite{kanagawa2026gaussian}. We present aspects of this in the language of abstract Wiener spaces \cite{Chiusole2026} to show how to interpret expressions $f(x)(\tilde{Z})$ for $x \in \R^d$. Moreover, we define $f(X)(\tilde{Z})$, where $X$ is random, and explain derivatives of $f$ in random directions in the setting of the article.
An alternative approach, pursued by Owhadi, Scovel, et al., is to consider bounded functionals on a quadratic separable Banach space $\mathcal B$ and to construct a Gaussian measure $\mathcal B$ \cite{Owhadi_Scovel_2019,CHENOwhadi2021,Chen2024}.

\subsection{Abstract Wiener space realisation of the GP}
Recall that in \cref{sec:Setting}, we consider a symmetric positive-definite kernel $k\colon \R^d \times \R^d \to \R$ with separable RKHS $(U,\langle \cdot , \cdot \rangle_U)$. There exists an abstract Wiener space $(\mathcal{B},U,\mu)$ with Cameron-Martin space $U\subset \mathcal{B}$, where $\mu$ is a centred Gaussian measure on $\mathcal{B}$ \cite{gross1967abstract,Chiusole2026}. Consider the canonical Paley-Wiener isometry
\[
\mathcal I\colon U\longrightarrow L^2(\mathcal B,\mu),
\qquad
\mathbb E_\mu[\mathcal I(u)\mathcal I(v)]=\langle u,v\rangle_U.
\]
Let $m \in U$ and define
\begin{equation}\label{eq:AWSGP}
	\tilde Z \colon \R^d \to L^2(\mathcal{B},\mu), 
	\quad
		\tilde Z(y):=m(y)+\mathcal I(k(y,\cdot )).
\end{equation}
The random element $\tilde{Z}$ defined in \eqref{eq:AWSGP} is a Gaussian process with mean $m$ and covariance kernel $k$, in the sense that its finite-dimensional distributions are Gaussian with mean vector $(m(y_i))_{i=1}^s$ and covariance matrix $(k(y_i,y_j))_{i=1}^s$ for any finite set $y_1,\ldots,y_s \in \R^d$ and $s\in \N$.

%\begin{proof}
%	Fix arbitrary points $y_1,\dots,y_s \in \mathbb{R}^d$ and define
%	\[
%	X_i := \mathcal I\bigl(k(y_i,\cdot)\bigr), \qquad i=1,\dots,s.
%	\]
%	Since $k(y_i,\cdot) \in U$ and $\mathcal I:U\to L^2(\mathcal B,\mu)$ is the Paley--Wiener isometry, the vector $(X_1,\dots,X_s)$ is jointly Gaussian and centered. Indeed, for any $a=(a_1,\dots,a_s)\in\mathbb R^s$,
%	\[
%	\sum_{i=1}^s a_i X_i
%	= \mathcal I\!\left(\sum_{i=1}^s a_i k(y_i,\cdot)\right),
%	\]
%	which is a Gaussian random variable with mean $0$. Its variance is
%	\[
%	\mathbb E_\mu\!\left[\left(\sum_{i=1}^s a_i X_i\right)^2\right]
%	= \left\|\sum_{i=1}^s a_i k(y_i,\cdot)\right\|_U^2
%	= \sum_{i,j=1}^s a_i a_j \,\langle k(y_i,\cdot),k(y_j,\cdot)\rangle_U.
%	\]
%	By the reproducing property of the RKHS,
%	\[
%	\langle k(y_i,\cdot),k(y_j,\cdot)\rangle_U = k(y_i,y_j),
%	\]
%	so
%	\[
%	\operatorname{Cov}(X_i,X_j)=k(y_i,y_j).
%	\]
%	Therefore
%	\[
%	(\tilde Z(y_1),\dots,\tilde Z(y_s))
%	= \bigl(m(y_1),\dots,m(y_s)\bigr) + (X_1,\dots,X_s)
%	\]
%	gives a Gaussian vector with mean vector
%	\[
%	\bigl(m(y_1),\dots,m(y_s)\bigr)
%	\]
%	and covariance matrix
%	\[
%	\bigl(k(y_i,y_j)\bigr)_{i,j=1}^s.
%	\]
%	Hence $\tilde Z$ is a Gaussian process with mean function $m$ and covariance kernel $k$.
%\end{proof}

\subsection{Application of functionals to GPs}

For a continuously Fr\'echet differentiable family of functionals $f \colon \R^d \to U^\ast$, define
\[
f(x)(\tilde Z) := f(x)(m) + \mathcal I (\mathrm{Riesz}^{-1}(f(x))) \quad \in L^2(\mathcal{B},\mu)
\]
where $\mathrm{Riesz} \colon U \to U^\ast$ is the Riesz isomorphism $\mathrm{Riesz}(u)(v) = \langle u, v\rangle_U$.

\begin{example}[Point evaluation]
Let $f(y) = \delta_y \in U^\ast$ be evaluation functionals for $y\in \R^d$. Then, by the reproducing property, $\delta_y(u) = \langle u, k(y,\cdot) \rangle_U$ for all $u\in U$ and $\mathrm{Riesz}^{-1}(\delta_y) = k(y,\cdot)$. Thus
\[
f(y)(\tilde Z) = \delta_y(m) + \mathcal I (\mathrm{Riesz}^{-1}(\delta_y))
= m(y) + \mathcal I(k(y,\cdot))
\in L^2(\mathcal B,\mu).
\]
This coincides with $\tilde Z(y)$ in \eqref{eq:AWSGP}.
\end{example}

\subsection{Application of random functionals to GPs}\label{sec:RandomFunctoGPApp}

Let $X$ be a random variable on the probability space $(\Omega,\mathbb{P})$ (independent of $\tilde Z$). Assume that $\mathbb{E}_{\mathbb{P}}\bigl[\|f(X)\|_{U^\ast}^2\bigr] < \infty$.

\subsubsection{Definition and well-definedness}

\begin{proposition}[Definition of $f(X)(\widetilde{Z})$]\label{prop:DeffXZ}
The element
\begin{equation}\label{eq:FXZ}
	f(X)(\widetilde{Z})	:= f(X)(m)	+ \mathcal{I}\left(\mathrm{Riesz}^{-1}(f(X))\right)
\end{equation}
can be identified naturally with an element in $L^2(\Omega \times \mathcal{B},\mathbb{P} \otimes \mu)$. 
\end{proposition}

\begin{proof}
For any $u\in U$ we have \[f(X)(u)\in L^2(\Omega,\mathbb{P})\] because $\mathbb{E}_{\mathbb{P}}\bigl[|f(X)(u)|^2\bigr]  \leq \mathbb{E}_{\mathbb{P}}\bigl[\|f(X)\|_{U^\ast}^2\bigr] \| u\|^2_{U}< \infty$.

Let $h_X = \operatorname{Riesz}^{-1}(f(X))$. For any $u\in U$ we have $\langle h_X,u\rangle_U = f(X)(u) \in L^2(\Omega,\mathbb{P})$.
Let $(e_j)_j$ be an orthonormal basis of $U$. Define
\[
\mathcal{I}(h_X)
= \lim_{N\to\infty}\sum_{j=1}^{N}
\underbrace{ \underbrace{\langle h_X,e_j\rangle_{U}}_{\in  L^2(\Omega,\mathbb{P})} \underbrace{\mathcal{I}(e_j)}_{\in L^2(\mathcal{B},\mu)}}_{\in L^2(\Omega \times \mathcal{B},\mathbb{P} \otimes \mu)}.
\]

The limit exists in $L^2(\Omega \times \mathcal{B},\mathbb{P} \otimes \mu)$ because the partial sums form a Cauchy sequence in
$L^2(\Omega \times \mathcal{B},\mathbb{P} \otimes \mu)$: for $M<N$, using Parseval's identity
\[
\begin{aligned}
	\mathbb E_{\mathbb P\otimes\mu} \left[\left|
	\sum_{j=M+1}^N
	\langle h_X,e_j\rangle_U\, \mathcal I(e_j) 
	\right|^2
	\right]
	&=\mathbb E_{\mathbb P\otimes\mu} \left[
	\sum_{j=M+1}^N
	|\langle h_X,e_j\rangle_U  \mathcal I(e_j) |^2
	\right]\\
	&= \sum_{j=M+1}^N
	\mathbb E_{\mathbb P} [|\langle h_X,e_j\rangle_U|^2] \underbrace{\mathbb E_{\mu}[|\mathcal I(e_j)|^2]}_{=1}\\
	&=\mathbb E_{\mathbb P}\left[
	\sum_{j=M+1}^N|\langle h_X,e_j\rangle_U|^2
	\right]\xrightarrow{(M,N)\to \infty} 0.
\end{aligned}
\]
Notice that $\mathcal{I}(h_X)$ is basis independent.
Now we can define $f(X)(\widetilde{Z}) \in L^2(\Omega \times \mathcal{B},\mathbb{P} \otimes \mu)$ by
\[
f(X)(\widetilde{Z})
= f(X)(m)
+ \mathcal{I}\left(h_X\right).
\]
\end{proof}

\subsubsection{Conditional probabilities of $f(X)(\tilde Z)$}\label{sec:CondPropAppendix}

With the definition of $f(X)(\tilde Z)$ in \cref{prop:DeffXZ}, conditionally on $X$, the random variable $f(X)(\tilde Z)$ is Gaussian, with
\begin{equation}\label{eq:conditional-law-random-functional}
	f(X)(\tilde Z)\mid X
	\sim \mathcal N\!\left(
	f(X)(m),\|f(X)\|_{U^\ast}^2
	\right).
\end{equation}
More generally, if $X_1,\ldots,X_s$ are $\R^d$-valued random variables satisfying the corresponding integrability conditions, then, conditionally on $(X_1,\ldots,X_s)$, the vector
\[
\bigl(f(X_1)(\tilde Z),\ldots,f(X_s)(\tilde Z)\bigr)
\]
is Gaussian with conditional mean vector $(f(X_i)(m))_{i=1}^s$ and conditional covariance matrix
\begin{equation}\label{eq:conditional-covariance-random-functional}
	\left(
	\left\langle
	f(X_i),
	f(X_j)
	\right\rangle_{U^\ast}
	\right)_{i,j=1}^s = \left(
	\left\langle
	\mathrm{Riesz}^{-1}(f(X_i)),
	\mathrm{Riesz}^{-1}(f(X_j))
	\right\rangle_U
	\right)_{i,j=1}^s.
\end{equation}
Its unconditional law need not be Gaussian, since both the conditional mean and the conditional covariance may depend on the random arguments.

\begin{example}[Evaluation at a random point]
	Let $f(x)=\delta_x$ and suppose that
	\[
	\mathbb E[k(X,X)]<\infty.
	\]
	Since $\mathrm{Riesz}^{-1}(\delta_X)=k(X,\cdot)$ and
	$\|\delta_X\|_{U^\ast}^2=k(X,X)$, definition
	\eqref{eq:FXZ} gives
	\[
	\delta_X(\tilde Z)
	=m(X)+\mathcal I(k(X,\cdot))
	\quad\in L^2(\Omega\times\mathcal B,\mathbb P\otimes\mu).
	\]
	Conditionally on $X$, one has
	\[
	\delta_X(\tilde Z)\mid X
	\sim \mathcal N\bigl(m(X),k(X,X)\bigr).
	\]
	%This random variable is denoted by $\tilde Z(X)$.
\end{example}

\subsection{Derivatives along random directions}\label{sec:derivs-random-directions}

Let $y\in\mathbb R^d$ be fixed and let $\varepsilon\colon\Omega\to\mathbb R^d$ be a random variable, independent of $\widetilde Z$, such that
\[
\mathbb E_{\mathbb P}[|\varepsilon|^2]<\infty.
\]
Since $f\colon\mathbb R^d\to U^\ast$ is continuously Fr\'echet differentiable, its derivative at $y$ is a bounded linear map $Df(y)\colon\mathbb R^d\longrightarrow U^\ast$.
\begin{definition}\label{def:Dfyeps}
Define the derivative $Df(y)[\varepsilon] \colon \Omega \to U^\ast$ of $f$ at $y$ along the random direction $\varepsilon$ pointwise by
\begin{equation}\label{eq:random-directional-derivative}
	Df(y)[\varepsilon](\omega):=Df(y)[\varepsilon(\omega)],
	\qquad \omega\in\Omega.
\end{equation}
\end{definition}

Note that $Df(y)[\varepsilon]$ is a measurable $U^\ast$-valued random variable. Moreover,
\[
\mathbb E_{\mathbb P}\bigl[\|Df(y)[\varepsilon]\|_{U^\ast}^2\bigr]
\leq \|Df(y)\|_{\mathcal L(\mathbb R^d,U^\ast)}^2
\mathbb E_{\mathbb P}[|\varepsilon|^2]
<\infty.
\]
Consequently, the construction in the preceding subsection applies to this random functional. Denoting by $\widetilde{\mathcal I}$ the extension of the Paley--Wiener map to square-integrable $U$-valued random variables constructed above, we define
\begin{equation}\label{eq:random-directional-derivative-applied-to-GP}
Df(y)[\varepsilon](\widetilde Z)
:=Df(y)[\varepsilon](m)
+\widetilde{\mathcal I}\!\left(
\operatorname{Riesz}^{-1}(Df(y)[\varepsilon])
\right)
\in L^2(\Omega\times\mathcal B,\mathbb P\otimes\mu).
\end{equation}
Conditionally on $\varepsilon$, this random variable is Gaussian and satisfies
\begin{equation}\label{eq:conditional-law-random-directional-derivative}
Df(y)[\varepsilon](\widetilde Z)\mid\varepsilon
\sim
\mathcal N\!\left(
Df(y)[\varepsilon](m),
\|Df(y)[\varepsilon]\|_{U^\ast}^2
\right).
\end{equation}

Equivalently, writing $\varepsilon=(\varepsilon_1,\ldots,\varepsilon_d)$, linearity of $Df(y)$ gives
\[
Df(y)[\varepsilon]
=\sum_{r=1}^d\varepsilon_r\,\partial_r f(y)
\quad\text{in }U^\ast
\quad \text{and hence}\quad
Df(y)[\varepsilon](\widetilde Z)
=\sum_{r=1}^d\varepsilon_r\,\partial_r f(y)(\widetilde Z).
\]
\begin{lemma}
\Cref{def:Dfyeps} of $Df(y)[\varepsilon]$ agrees almost surely with the pathwise directional derivative in $U^\ast$.
\end{lemma}
\begin{proof}
For $t\neq0$ define the $U^\ast$-valued random variable
\begin{equation}\label{eq:Qt}
Q_t:=\frac{f(y+t\varepsilon)-f(y)}{t}.
\end{equation}
For every $\omega\in\Omega$, the fundamental theorem of calculus gives
\begin{equation}\label{eq:random-direction-difference-quotient}
	Q_t(\omega)
	=\int_0^1
	Df\bigl(y+st\varepsilon(\omega)\bigr)
	[\varepsilon(\omega)]\,\mathrm ds.
\end{equation}
Since $Df$ is continuous, the integrand converges in $U^\ast$, uniformly in $s\in[0,1]$, to $Df(y)[\varepsilon(\omega)]$ as $t\to0$. Consequently,
\[
Q_t\longrightarrow Df(y)[\varepsilon]
\qquad\text{in }U^\ast\quad\mathbb P\text{-almost surely}.
\]
\end{proof}

%The following condition upgrades this pathwise convergence to mean-square convergence. 
\begin{lemma}\label{lem:L2convergenceDerivative}
Suppose that, for some $t_0>0$,
	\begin{equation}\label{eq:random-direction-domination}
		\mathbb E_{\mathbb P}\!\left[
		|\varepsilon|^2
		\sup_{|r|\leq t_0}
		\|Df(y+r\varepsilon)\|_{\mathcal L(\mathbb R^d,U^\ast)}^2
		\right]<\infty.
	\end{equation}
Then $Q_t$ of \eqref{eq:Qt} converges to $Df(y)[\varepsilon]$ in $L^2(\Omega,\mathbb{P},U^\ast)$.
\end{lemma}
\begin{proof}
For $0<|t|\leq t_0$, equation \eqref{eq:random-direction-difference-quotient} implies
\[
\|Q_t\|_{U^\ast}
\leq |\varepsilon|
\sup_{|r|\leq t_0}
\|Df(y+r\varepsilon)\|_{\mathcal L(\mathbb R^d,U^\ast)}.
\]
The same bound holds for $\|Df(y)[\varepsilon]\|_{U^\ast}$ because the supremum includes $r=0$. Hence
\[
\|Q_t-Df(y)[\varepsilon]\|_{U^\ast}^2
\leq
4|\varepsilon|^2
\sup_{|r|\leq t_0}
\|Df(y+r\varepsilon)\|_{
\mathcal L(\mathbb R^d,U^\ast)}^2.
\]
The right-hand side is integrable by \eqref{eq:random-direction-domination}. Dominated convergence therefore yields
\begin{equation}\label{eq:random-direction-L2-convergence}
Q_t\longrightarrow Df(y)[\varepsilon]
\qquad\text{in }L^2(\Omega,\mathbb{P},U^\ast).
\end{equation}
\end{proof}

\Cref{lem:L2convergenceDerivative} applies when $Q_t$ and $Df(y)[\varepsilon]$ are applied to $\tilde Z$.

\begin{lemma}
	Suppose that for some $t_0>0$ \eqref{eq:random-direction-domination} holds true.
	Then $Q_t(\tilde{Z})$ of \eqref{eq:Qt} converges to $Df(y)[\varepsilon](\tilde{Z})$ in $L^2(\Omega\times \mathcal B ,\mathbb P \otimes \mu)$.
\end{lemma}

\begin{proof}
Define the linear map
\[
\Phi\colon L^2(\Omega,U^\ast)
\longrightarrow L^2(\Omega\times\mathcal B,
\mathbb P\otimes\mu),
\qquad
\Phi(G):=G(m)+\widetilde{\mathcal I}
\bigl(\operatorname{Riesz}^{-1}G\bigr).
\]
The two terms on the right are orthogonal in
$L^2(\Omega\times\mathcal B,\mathbb P\otimes\mu)$, since the Paley--Wiener term is centred with respect to $\mu$. Moreover, the Paley--Wiener isometry and the Riesz isometry give
\[
\begin{aligned}
\|\Phi(G)\|_{L^2(\mathbb P\otimes\mu)}^2
&=\mathbb E_{\mathbb P}[|G(m)|^2]
 +\mathbb E_{\mathbb P}[\|G\|_{U^\ast}^2]
\leq (\|m\|_U^2+1)
\|G\|_{L^2(\Omega;U^\ast)}^2.
\end{aligned}
\]
Thus $\Phi$ is a continuous linear map. By linearity and the definition of applying a random functional to $\widetilde Z$,
\[
\Phi(Q_t)
=\frac{f(y+t\varepsilon)(\widetilde Z)
-f(y)(\widetilde Z)}{t},
\qquad
\Phi\bigl(Df(y)[\varepsilon]\bigr)
=Df(y)[\varepsilon](\widetilde Z).
\]
Applying $\Phi$ to \eqref{eq:random-direction-L2-convergence} therefore proves
\[
\frac{f(y+t\varepsilon)(\widetilde Z)-f(y)(\widetilde Z)}{t}
\longrightarrow Df(y)[\varepsilon](\widetilde Z)
\quad\text{in }L^2(\Omega\times\mathcal B,
\mathbb P\otimes\mu).
\]

\end{proof}

\section{Comparison of the processes $S$ and $Z$}\label{sec:CompareSZ}

Recall that the GP $S$ from \eqref{eq:SDef} (approximated by $Z^{[j]}$) is itself an approximation to the stochastic process $Z$ defined in \eqref{eq:defZ}. Let us compare its mean and variances. For ease of notation, we restrict to a 1-dimensional GP index set $y \in \R$ and an observation at a single noisy location $y^\ast \in \R$, i.e. $n=d=1$.

To prepare the statement, consider the following Lemma.

\begin{lemma}\label{lem:EXVarX}
	Let $(Y,A,B)^\top \sim \mathcal{N}(\mu, \Sigma)$ be jointly Gaussian distributed with 
	\[
	\mu = \begin{pmatrix}\mu_Y\\ \mu_A\\ \mu_B\end{pmatrix}
	\qquad
	\Sigma = \begin{pmatrix} 
		\Sigma_{YY} & \Sigma_{YA} & \Sigma_{YB} \\ 
		\Sigma_{AY} & \Sigma_{AA} & \Sigma_{AB} \\ 
		\Sigma_{BY} & \Sigma_{BA} & \Sigma_{BB} 
	\end{pmatrix},
	\]
	where the covariance matrix of $(A,B)$ is positive definite, \begin{equation}\label{eq:ABCovCondApp}\Sigma_{AA}\Sigma_{BB}-\Sigma_{AB}^2 > 0.\end{equation}
	Let $b \in \R$ and $\eps \sim \mathcal N(0,\sigma^2)$. Assume that $(Y,A,B)$ and $\eps$ are independent.
	Consider
	\[
	X = Y | \{  A+\eps B = 0 \} \qquad \tilde X =  Y | \{ A+\eps b = 0 \}.
	\]
	Then the first two moments of $X$ and $\tilde X$ exist. The following expansions in $\sigma$ of expected values of $X$ and $\tilde X$ apply:
	\begin{equation}\label{eq:EFormulasAppendix}%\label{eq:EFormulas}
		\begin{split}
			\mathbb{E}[\tilde{X}] &= \mu_Y - \frac{\Sigma_{YA}\mu_A}{\Sigma_{AA}+b^2 \sigma^2}= \mu_Y - \frac{\Sigma_{YA}\mu_A}{\Sigma_{AA}} + \sigma^2 \left( \frac{b^2 \Sigma_{YA}\mu_A}{\Sigma_{AA}^2} \right)+ \mathcal O(\sigma^4)\\
			\mathbb{E}[X] &= \mu_Y - \frac{\Sigma_{YA}\mu_A}{\Sigma_{AA}} + \sigma^2 \Big[ \frac{\mu_B^2 \Sigma_{YA}\mu_A}{\Sigma_{AA}^2} - \frac{3\mu_B\,\Sigma_{AB}\Sigma_{YA}\mu_A^2}{\Sigma_{AA}^3} + \frac{3\mu_B\,\Sigma_{AB}\Sigma_{YA}}{\Sigma_{AA}^2} \\
			&+ \frac{\mu_B\,\Sigma_{YB}\mu_A^2}{\Sigma_{AA}^2} - \frac{\mu_B\,\Sigma_{YB}}{\Sigma_{AA}} + \frac{2\Sigma_{AB}^2\Sigma_{YA}\mu_A^2}{\Sigma_{AA}^4} 
			- \frac{6\Sigma_{AB}^2\Sigma_{YA}}{\Sigma_{AA}^3} - \frac{\Sigma_{AB}\Sigma_{YB}\mu_A^3}{\Sigma_{AA}^3} \\
			& + \frac{3\Sigma_{AB}\Sigma_{YB}\mu_A}{\Sigma_{AA}^2} + \frac{\Sigma_{YA}\mu_A\Sigma_{BB}}{\Sigma_{AA}^2} \Big] + \mathcal O(\sigma^4).
		\end{split}
	\end{equation}
	For the variances we have
	\begin{equation}\label{eq:VarFormulasAppendix}%\label{eq:VarFormulas}
		\begin{split}
			\mathrm{Var}(\tilde{X}) &=  \Sigma_{YY} - \frac{\Sigma_{YA}^2}{\Sigma_{AA}+b^2 \sigma^2}
			=\Sigma_{YY} - \frac{\Sigma_{YA}^2}{\Sigma_{AA}} + \sigma^2 \left( \frac{b^2 \Sigma_{YA}^2}{\Sigma_{AA}^2} \right)+ \mathcal O(\sigma^4)\\
			\mathrm{Var}(X) &= \Sigma_{YY} - \frac{\Sigma_{YA}^2}{\Sigma_{AA}} + \sigma^2 \Big[ \frac{\mu_B^2 \Sigma_{YA}^2}{\Sigma_{AA}^2} - \frac{6\mu_B\,\Sigma_{AB}\Sigma_{YA}^2\mu_A}{\Sigma_{AA}^3} + \frac{4\mu_B\,\Sigma_{YA}\Sigma_{YB}\mu_A}{\Sigma_{AA}^2} \\
			& + \frac{6\Sigma_{AB}^2\Sigma_{YA}^2\mu_A^2}{\Sigma_{AA}^4} - \frac{6\Sigma_{AB}^2\Sigma_{YA}^2}{\Sigma_{AA}^3} 
			- \frac{6\Sigma_{AB}\Sigma_{YA}\Sigma_{YB}\mu_A^2}{\Sigma_{AA}^3} + \frac{6\Sigma_{AB}\Sigma_{YA}\Sigma_{YB}}{\Sigma_{AA}^2} \\
			& + \frac{\Sigma_{YA}^2\Sigma_{BB}}{\Sigma_{AA}^2} + \frac{\Sigma_{YB}^2\mu_A^2}{\Sigma_{AA}^2} - \frac{\Sigma_{YB}^2}{\Sigma_{AA}} \Big] + \mathcal O(\sigma^4).
		\end{split}
	\end{equation}
	
\end{lemma}

\begin{proof}
	Denote $\tilde D = A + \eps b$. 
	By the formula for the conditional expectation, we have for $\tilde{X} = Y|\{\tilde D = 0\}$
	\begin{equation}\label{eq:ComputeEXtilde}
		\begin{split}
		\mathbb{E}[\tilde{X}] &= \mu_Y + \frac{\mathrm{Cov}(Y,\tilde D)}{\mathrm{Var}(\tilde D)}(0-\mathbb{E}[\tilde D])
		= \mu_Y - \frac{\Sigma_{YA}\mu_A}{\Sigma_{AA}+b^2 \sigma^2}\\
		&= \mu_Y - \frac{\Sigma_{YA}\mu_A}{\Sigma_{AA}} + \sigma^2 \left( \frac{b^2 \Sigma_{YA}\mu_A}{\Sigma_{AA}^2} \right)+ \mathcal O(\sigma^4)
		\end{split}
	\end{equation}
	where $\Sigma_{AA}>0$ is guaranteed by \eqref{eq:ABCovCondApp}.
	This verifies $\mathbb{E}[\tilde{X}]$ given in \eqref{eq:EFormulasAppendix}.
	
	By the formula for the conditional variance, we have
	\begin{equation}\label{eq:ComputeVarXtilde}
		\begin{split}
		\mathrm{Var}(\tilde{X}) &= \Sigma_{YY} - \frac{\mathrm{Cov}(Y,\tilde D)^2}{\mathrm{Var}(\tilde D)}
		= \Sigma_{YY} - \frac{\Sigma_{YA}^2}{\Sigma_{AA}+b^2 \sigma^2}\\
		&= \Sigma_{YY} - \frac{\Sigma_{YA}^2}{\Sigma_{AA}} + \sigma^2 \left( \frac{b^2 \Sigma_{YA}^2}{\Sigma_{AA}^2} \right) + \mathcal O(\sigma^4).
		\end{split}
	\end{equation}
	This verifies $\mathrm{Var}[\tilde{X}]$ given in \eqref{eq:VarFormulasAppendix}.
	
	Denote $D = A + \eps B$. For any $e \in \R$ the random variable $(Y,D)| \{\eps = e\}$ is jointly Gaussian. We can, then, compute the conditional mean and covariance of $X = Y|\{D=0\}$ using the law of total expectation and total variance.
	
	To prepare this, we compute the mean $M(e)$ and variance $V(e)$ of $Y | \{D=0,\eps = e\}$:
	\begin{align*}
		M(e) &= \mathbb{E}[Y | \{D=0,\eps = e\}] 
		= \mu_Y + \frac{\mathrm{Cov}(Y,D | \{\eps = e\})}{\mathrm{Var}(D | \{\eps = e\})}(0-\mathbb{E}[D | \{\eps = e\}])\\
		&= \mu_Y - \frac{\Sigma_{YA} + e \Sigma_{YB}}{\Sigma_{AA} + 2e \Sigma_{AB} + e^2 \Sigma_{BB}}(\mu_A + e \mu_B)
	\end{align*}
	
	\begin{align*}
		V(e) &= \mathrm{Var}[Y | \{D=0,\eps = e\}] 
		= \mathrm{Var}[Y | \eps = e] - \frac{\mathrm{Cov}(Y,D | \{\eps = e\})^2}{\mathrm{Var}(D | \{\eps = e\})}\\
		&= \Sigma_{YY} - \frac{(\Sigma_{YA} + e \Sigma_{YB})^2}{\Sigma_{AA} + 2e \Sigma_{AB} + e^2 \Sigma_{BB}}
	\end{align*}
	
	For $M(e)$ and $V(e)$ the denominator is a parabola in $e$ with strictly positive minimum:
	\begin{equation}\label{eq:VarDePos}
		\mathrm{Var}(D | \{\eps = e\}) = \Sigma_{AA} + 2e \Sigma_{AB} + e^2 \Sigma_{BB} \ge \frac{\Sigma_{AA}\Sigma_{BB}-\Sigma_{AB}^2}{\Sigma_{BB}} >0,
	\end{equation}
	where positivity follows from \eqref{eq:ABCovCondApp}. % It is, therefore, bounded away from 0.
	
	%Notice that the denominators $\Sigma_{AA} + 2e \Sigma_{AB} + e^2 \Sigma_{BB}$ in the expressions for $M(e)$ and $V(e)$ do not have any real roots as by \eqref{eq:ABCovCondApp}.
	
	The probability density function of $D|\{\eps=e\} = A+eB$ is given as
	\begin{equation*}
		f_{D | \{\eps = e\}}(d) = f_{D|\eps}(d|e) = \frac{1}{\sqrt{2\pi (\Sigma_{AA} + 2e \Sigma_{AB} + e^2 \Sigma_{BB})}} \exp\left( -\frac{(d - (\mu_A + e \mu_B))^2}{2(\Sigma_{AA} + 2e \Sigma_{AB} + e^2 \Sigma_{BB})} \right).
	\end{equation*}
	
	By the law of total expectation,
	\begin{equation}\label{eq:totalExp}
		\begin{split}
			\mathbb E[X]
			&=\mathbb E[Y|\{D=0\}]
			= \mathbb E_{\eps|D=0} \left[\mathbb E[Y|\{D=0,\eps\}] \right]
			= \mathbb E_{\eps|D=0} \left[ M(\eps) \right]\\
			&= \int M(e) f_{\eps | D }(e|0) \d e,
		\end{split}
	\end{equation}
	where $f_{\eps | D }(e|0)$ is the value at $e$ of the probability density function of $\eps | \{ D=0\}$.
	By Bayes' Theorem
	\[
	f_{\eps | D }(e|0) = \frac{f_{D|\eps}(0|e)f_\eps(e)}{f_D(0)}
	= \frac{h(e)f_\eps(e)}{f_D(0)}, \quad \text{with}\quad h(e):=f_{D \mid \{\eps = e\}}(0)>0.
	\]
	Note that $h(e)>0$ and bounded on $\R$ (using \eqref{eq:VarDePos} and that $h(e)$ is $\mathcal O(1/|e|)$ as $|e|\to \infty$). Moreover,
	\[
	f_D(0) = \int f_{D|\eps}(0|e)f_\eps (e) \d e = \int h(e)f_\eps (e) \d e = \mathbb E_{\eps}[h(\eps)] >0.
	\]
	Plugging these expressions into \eqref{eq:totalExp} yields
	\begin{equation}\label{eq:EXIntegrals}
		\mathbb E[X] = \frac{\mathbb E_\eps[M(\eps)h(\eps)]}{\mathbb E_\eps[h(\eps)]}.
	\end{equation}
	Inspecting the expressions for $M(e)$ and $h(e)$, we see that also $M(e)h(e)$ is a bounded, smooth function on $\R$. % and $h(e)$ is $\mathcal O(1/|e|)$ as $|e| \to \infty$.
	With this, the Gaussianity of $\eps$, and $\mathbb E_{\eps}[h(\eps)] >0$, the expression \eqref{eq:EXIntegrals} exists.
	
	Also, the derivatives of $M(e)h(e)$ and $h(e)$ are bounded on $\R$ such that Taylor's theorem applies and the expectations $\mathbb E_\eps\left[\left.\frac{\d^k}{\d e^k}\right|_{e = \eps}(M(e)h(e))\right]$, $\mathbb E_\eps\left[\left.\frac{\d^k}{\d e^k}\right|_{e = \eps}h(e)\right]$ exist for all $k\in \mathbb N$. 
	%as the derivatives of $M(e)h(e)$ and $h(e)$ fall off at least as fast as $\mathcal O(1/|e|)$ as $|e| \to \infty$ and the Gaussianity of $\eps$. 
	The computation of an expansion of \eqref{eq:EXIntegrals} in $\sigma$ can be performed using a computer algebra system (CAS), see the \href{https://github.com/Christian-Offen/noisy-physicsGP}{GitHub repository}: the expressions $M(\eps)h(\eps)$ and $h(\eps)$ are expanded in $\eps$ to third order, then $\mathbb E_{\eps}$ is applied substituting $\mathbb E_{\eps}[\eps] = 0$, $\mathbb E_{\eps}[\eps^2] = \sigma^2$, $\mathbb E_{\eps}[\eps^3] = 0$. Then the fraction is again expanded to third order in $\sigma$. We obtain the formula stated in \eqref{eq:EFormulasAppendix}.

	%second order, then $\mathbb E_{\eps}$ is applied substituting $\mathbb E_{\eps}[\eps] = 0$, $\mathbb E_{\eps}[\eps^2] = \sigma^2$. Then the fraction is again expanded to second order in $\sigma$. We obtain the formula stated in \eqref{eq:EFormulasAppendix}.
	
	With the law of total variance using similar arguments as before, we have
	\begin{equation}\label{eq:totalVar}
		\begin{split}
			\mathrm{Var}(X) &= 
			\mathbb E_{\eps|D=0}[\mathrm{Var}(Y|\{D=0,\eps\})] 
			+ \mathrm{Var}_{\eps|D=0}(\mathbb E[Y|\{D=0,\eps\}]) \\
			&= \mathbb E_{\eps|D=0}[V(\eps)] + \mathbb E_{\eps|D=0}[M(\eps)^2] - (\mathbb E_{\eps|D=0}[M(\eps)])^2.
		\end{split}
	\end{equation}
	Expressing these conditional expectations as ratios of expectations over $\eps$ yields
	\begin{equation}\label{eq:VarXIntegrals}
		\mathrm{Var}(X) = \frac{\mathbb E_\eps[V(\eps)h(\eps)]}{\mathbb E_\eps[h(\eps)]} + \frac{\mathbb E_\eps[M(\eps)^2h(\eps)]}{\mathbb E_\eps[h(\eps)]} - \left( \frac{\mathbb E_\eps[M(\eps)h(\eps)]}{\mathbb E_\eps[h(\eps)]} \right)^2.
	\end{equation}
	With analogous arguments as for the expansion of \eqref{eq:EXIntegrals}, the computation of an expansion of \eqref{eq:VarXIntegrals} in $\sigma$ can again be performed using a computer algebra system (CAS) as done in \eqref{eq:EXIntegrals}. See the \href{https://github.com/Christian-Offen/noisy-physicsGP}{GitHub repository} for source code. We obtain the formula stated in \eqref{eq:VarFormulasAppendix}.
\end{proof}

\begin{remark}
	Looking at \eqref{eq:EFormulasAppendix}, \eqref{eq:VarFormulasAppendix}, notice that the expressions $\mathbb{E}[\tilde{X}]$ and $\mathrm{Var}(\tilde{X})$ of can be obtained from the expressions of $\mathbb{E}[{X}]$ and $\mathrm{Var}({X})$, where the variable $B = b$ is deterministic such that $\Sigma_{YB}=\Sigma_{AB}=\Sigma_{BB}=0$. 
	To first order, all expressions are independent of $B$ or $b$ and the expressions of $\mathbb{E}[\tilde{X}]$ and $\mathrm{Var}(\tilde{X})$ coincide with those of $\mathbb{E}[X]$ and $\mathrm{Var}({X})$ up to first order in $\sigma$.
\end{remark}

We proceed to compare the mean and variance of the stochastic processes $S$ and $Z$.

\begin{theorem}
	Let $y \in \R$ and
	\[b := f'(y^\ast)(\mathbb E[S]), \quad A = f(y^\ast)(\tilde{Z}) -z^\ast + \eta, \quad  B = f'(y^\ast)(\tilde{Z}), \quad Y = \tilde{Z}(y)\]
	and assume that the covariance matrix of $(A,B)$ is positive definite. Then expressions for series expansions as $\sigma \to 0$ with a remainder of $\mathcal O(\sigma^4)$ of the expected value and variance of $S(y)$ and $Z(y)$ can be obtained from \eqref{eq:EFormulasAppendix}, \eqref{eq:VarFormulasAppendix} with $\tilde X=S(y)$ and $X = Z(y)$.
	Expected value and variance of $S(y)$ and $Z(y)$ coincide up to including $\mathcal O(\sigma)$ terms.
	The $\mathcal O(\sigma^2)$ terms of $S(y)$ can be obtained from those of $Z(y)$ by disregarding the covariance between $(\tilde Z(y),f(y^\ast)(\tilde Z))$ and $f'(y^\ast)(\tilde Z)$ and replacing $\mathbb E[f'(y^\ast)(\tilde Z)]$ by $f'(y^\ast)(\mathbb E[S])$.
\end{theorem}

\begin{proof}
	%By linearity of the observable $f'(y^\ast)(\cdot)$, $b$ is the expected value $\mathbb E [f'(y^\ast)(S)]$. 
	Set
	\[A = f(y^\ast)(\tilde{Z}) -z^\ast + \eta, \quad  B = f'(y^\ast)(\tilde{Z}), \quad Y = \tilde{Z}(y).\]
	Since the observables $f(y^\ast)(\cdot)$, $f'(y^\ast)(\cdot)$ are linear, $(Y,A,B)$ is jointly Gaussian. \Cref{lem:EXVarX} applies with $X = Z(y)$.
	For sufficiently small $\sigma_0>0$, for all $\sigma <\sigma_0$ the iteration map $g$ is a global contraction and its fixed point is unique and depends smoothly on $\sigma^2$ and the GP $S(\sigma^2)$ is unique by \cref{thm:SComputeExistUnique} and \cref{prop:bConvergence}. Consider the scalar $b(\sigma) := f'(y^\ast)(\mathbb E[S(\sigma^2)])$. We have $b(\sigma) = b(0) + \mathcal O(\sigma^2)$.
	Now the computation of \eqref{eq:ComputeEXtilde} and \eqref{eq:ComputeVarXtilde} apply with $\tilde X = S(y)$.
\end{proof}

\section{Sampling of moment estimators for posterior $\mathring Z$}\label{app:MCMCDetails}

Estimations of mean and covariance of the process $\mathring Z$ of \eqref{eq:defZRing} have been obtained as follows.
First consider the noisy $n$ input locations $x_i = y_i^\ast -\eps_i$ with $\boldsymbol{X} = (X_1,\ldots,X_n) \sim \mathcal{N}(\boldsymbol{y}^\ast,\Sigma_{\eps})$ that are non-deterministic with symmetric, positive definite $\Sigma_{\eps}$. 
The probability density $p_X(\boldsymbol{x}) = \mathcal{N}(\boldsymbol{x}; \boldsymbol{y}^\ast, \Sigma_{\boldsymbol{\eps}})$ is
\begin{equation*}
	p_X(\boldsymbol{x}) = \frac{1}{(2\pi)^{nd/2} \sqrt{\det \Sigma_{\boldsymbol{\epsilon}}}} \exp\left( -\frac{1}{2} (\boldsymbol{x} - \boldsymbol{y}^\ast)^\top \Sigma_{\boldsymbol{\epsilon}}^{-1} (\boldsymbol{x} - \boldsymbol{y}^\ast) \right).
\end{equation*}

Recall the following notation and formulas from \cref{sec:MathringZExistence}.
For $y\in \R^d$ let $\boldsymbol{k}_{\boldsymbol{x}}(y) = (f(x_1)(k(y,\cdot)), \ldots, f(x_n)(k(y,\cdot)))^\top \in \mathbb{R}^n$. Let $\boldsymbol W = f(\boldsymbol X)(\tilde Z) + \boldsymbol{\eta}$, where $\boldsymbol \eta$ is the output noise.
We have the conditional likelihood density
\begin{equation*}
	p_{W|X}(\boldsymbol{z}^\ast \mid \boldsymbol{x}) = \frac{1}{(2\pi)^{n/2} \sqrt{\det \Sigma_{WW}(\boldsymbol{x})}} \exp\left( -\frac{1}{2} (\boldsymbol{z}^\ast - \boldsymbol{f}(\boldsymbol{x})(m))^\top \Sigma_{WW}(\boldsymbol{x})^{-1} (\boldsymbol{z}^\ast - \boldsymbol{f}(\boldsymbol{x})(m)) \right).
\end{equation*}

Draw samples
\[
\boldsymbol{x}^{(1)}, \dots, \boldsymbol{x}^{(M)} \sim p_{X|W}(\boldsymbol{x} \mid \boldsymbol{z}^\ast)
\propto p_{W|X}(\boldsymbol{z}^\ast \mid \boldsymbol{x}) \, p_X(\boldsymbol{x})
\]
using Markov Chain Monte Carlo (MCMC) sampling \cite{Robert2004,Brooks2011} with sufficient burn-in period (exclusion of initial iterations).
Add deterministic components to the samples as required by the experiment.

Recall from \eqref{eq:mathringMuX}, \eqref{eq:mathringSigmaX} that the conditional mean and variance of $\tilde Z(y) |\{\boldsymbol W = \boldsymbol{z}^\ast, \boldsymbol{X} = \boldsymbol{x} \}\sim \mathcal N(	\mathring{\mu}_{\boldsymbol{x}}(y), \mathring{\Sigma}_{\boldsymbol{x}}(y) )$ fulfil 
\begin{align}\label{eq:mathringMuXApp}
	\mathring{\mu}_{\boldsymbol{x}}(y) &= m(y) + \boldsymbol{k}_{\boldsymbol{x}}(y)^\top \Sigma_{WW}(\boldsymbol x)^{-1} (\boldsymbol{z}^\ast - \boldsymbol{f}(\boldsymbol{x})(m)), \\ \label{eq:mathringSigmaXApp}
	\mathring{\Sigma}_{\boldsymbol{x}}(y) &= k(y,y) - \boldsymbol{k}_{\boldsymbol{x}}(y)^\top \Sigma_{WW}(\boldsymbol x)^{-1} \boldsymbol{k}_{\boldsymbol{x}}(y).
\end{align}
Extend this definition to 
\[
\mathring{\Sigma}_{\boldsymbol{x}}(y,y') = k(y,y') - \boldsymbol{k}_{\boldsymbol{x}}(y)^\top \Sigma_{WW}(\boldsymbol x)^{-1} \boldsymbol{k}_{\boldsymbol{x}}(y').
\]

Given $M$ samples $\{\boldsymbol{x}^{(m)}\}_{m=1}^M$ we approximate
\begin{align*}
    \mathbb{E}[\mathring{Z}(y)] &\approx \bar{\mu}(y) := \frac{1}{M} \sum_{m=1}^M \mathring{\mu}_{\boldsymbol{x}^{(m)}}(y) \\
    \text{Cov}(\mathring{Z}(y), \mathring{Z}(y')) &\approx \frac{1}{M} \sum_{m=1}^M \mathring{\Sigma}_{\boldsymbol{x}^{(m)}}(y, y') + \frac{1}{M} \sum_{m=1}^M \left( \mathring{\mu}_{\boldsymbol{x}^{(m)}}(y) - \bar{\mu}(y) \right) \left( \mathring{\mu}_{\boldsymbol{x}^{(m)}}(y') - \bar{\mu}(y') \right) \\
    \text{Var}(\mathring{Z}(y)) &\approx \frac{1}{M} \sum_{m=1}^M \mathring{\Sigma}_{\boldsymbol{x}^{(m)}}(y, y) + \frac{1}{M} \sum_{m=1}^M \left( \mathring{\mu}_{\boldsymbol{x}^{(m)}}(y) - \bar{\mu}(y) \right)^2
\end{align*}

\printbibliography

\end{document}